\documentclass[10pt,twocolumn,letterpaper]{article}

\usepackage[pagenumbers]{cvpr} 

\usepackage{cuted} 

\usepackage{currfile} 
\usepackage{longtable}
\usepackage{threeparttable}
\usepackage{caption} 

\renewcommand{\paragraph}[1]{\vspace{.5em}\noindent\textbf{#1.}}

\usepackage[most]{tcolorbox}
\tcbuselibrary{listings,breakable,skins}
\newtcblisting[auto counter]{promptbox}[2][]{
    breakable,                
    enhanced,
    colback=gray!4,
    colframe=black!65,
    boxrule=0.5pt,
    arc=2pt,
    fonttitle=\bfseries\small,
    title={Prompt~\thetcbcounter: #2}, 
    listing only,             
    listing options={
        basicstyle=\footnotesize\ttfamily,
        breaklines=true,       
        breakindent=0pt,
        columns=fullflexible,
        keepspaces=true,
        literate={—}{{\textemdash}}1,
        escapeinside={(*@}{@*)}
    },
    #1                         
}

\AtEndPreamble{
    \crefname{tcb@cnt@promptbox}{Prompt}{Prompts}
    \Crefname{tcb@cnt@promptbox}{Prompt}{Prompts}
}

\definecolor{cvprblue}{rgb}{0.21,0.49,0.74}
\usepackage[pagebackref,breaklinks,colorlinks,allcolors=cvprblue]{hyperref}

\title{SwarmEQA: Multi-UAV Embodied Question Answering}

\author{
\parbox{0.95\textwidth}{
\centering
  \mbox{Maojia Wu$^{1}$,
  Bairong Zhang$^{1}$,
  Hangzheng Yu$^{1}$,
  Qingle Wu$^{1}$,
  Wei Suo$^{1\*}$\thanks{Corresponding author.},}
  \mbox{Zhenxuan Zeng$^{1}$,
  Zetong Liu$^{1}$,
  Peng Wang$^{1}$}\\
  $^{1}$School of Computer Science, Northwestern Polytechnical University, China.\\
  {\tt\small \{omige, zhangbairong, hangzhengyu, wuqingle.nwpu.edu.cn, zengzhenxuan, liuzetong\}@mail.nwpu.edu.cn, \{suowei, peng.wang\}@nwpu.edu.cn}\\
  {\tt\small Project Page: \url{https://omigeft.github.io/SwarmEQA-Project/}}
  }
}

\begin{document}
\maketitle

\setlength{\stripsep}{2pt}
\vspace{-5mm}

\begin{strip}
    \centering
    \includegraphics[width=\textwidth]{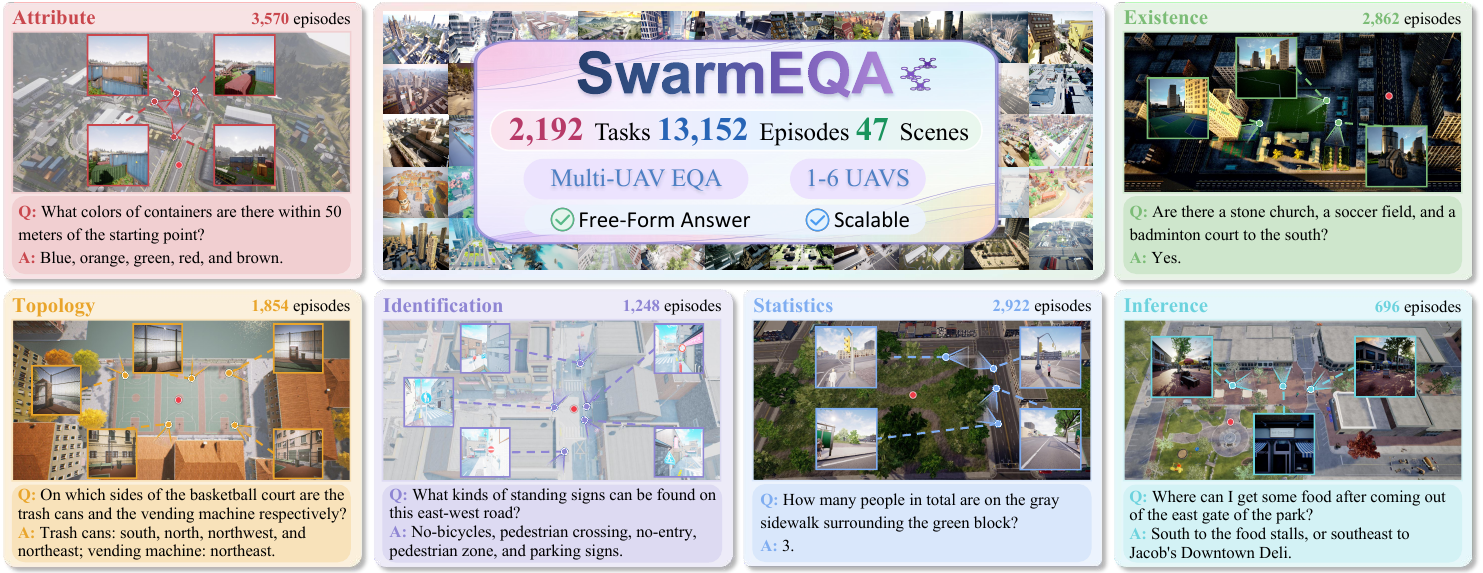}
    \captionsetup{hypcap=false}
    \captionof{figure}{\textbf{Overview of SwarmEQA.}
    SwarmEQA instantiates 2,192 scene-grounded EQA tasks across 47 AirSim scenes into 13,152 episodes with teams of 1--6 UAVs. Representative examples from the six question categories illustrate questions (Q), free-form reference answers (A), and the distributed key observation poses required for answering.}
    \label{fig:intro}
\end{strip}

\begin{abstract}

Multi-UAV embodied question answering (EQA) requires a team to actively gather spatially distributed evidence and provide an answer. However, existing benchmarks remain limited to single-agent, indoor, or passive multi-view settings. To bridge this gap, we introduce \textbf{SwarmEQA}, a simulation-based outdoor benchmark comprising 2,192 manually annotated EQA tasks across 47 AirSim scenes and 13,152 episodes instantiated with teams of 1 to 6 UAVs. Matched task instances across team sizes enable evaluation of answer quality and mission makespan under a shared protocol. We also present SurveyCorps, a centralized baseline that integrates cross-agent context in a fixed-size recurrent memory, predicts joint actions with a Flow-DiT action head, and estimates team-level termination from accumulated evidence. SurveyCorps is trained with SFT followed by GRPO. Experiments show that SurveyCorps outperforms the strongest training-free active baseline in answer accuracy, while scaling from 1 to 6 UAVs significantly reduces the maximum individual trajectory length while retaining competitive accuracy. SwarmEQA and SurveyCorps provide a controlled testbed for studying cross-agent evidence integration and coordinated exploration in outdoor UAV teams.

\end{abstract}

\section{Introduction}
\label{sec:intro}

Multi-UAV systems have demonstrated strong capabilities for collaborative perception and navigation in complex environments~\cite{zhou2022swarmwild,feng2025u2udataplus,Zha2026AirCopBench,wu2025aeroduo}. However, this autonomy typically operates within human-specified mission plans, and most existing systems lack mechanisms for translating high-level human needs into coordinated action~\cite{zhou2025hsiuav,li2026intentdriven}. For example, a rescue worker may ask ``How many survivors are still at the disaster site?'' Answering this question requires the system to interpret the request, autonomously organize a coordinated search, aggregate evidence across UAVs, and determine when sufficient evidence has been collected to provide an answer.

Embodied Question Answering (EQA) provides a natural formulation for this problem~\cite{das2018eqa}, requiring agents to actively explore the environment and gather question-relevant evidence before producing an answer. Existing EQA research has primarily considered single-robot settings, including indoor ground robots~\cite{ren2024exploreuntilconfident,majumdar2024openeqa,jiang2025expressbench} and, more recently, outdoor aerial robots~\cite{Zhao2025CityEQA,Lu2026ScoutVLA,Zhang2026ActiveFly}. Only a few studies have investigated multi-robot EQA, mainly with small-scale indoor ground platforms~\cite{tan2020multiagentiqa,zhang2026commcp}. But these existing settings do not fully capture large-scale and time-critical missions in which question-relevant evidence is spatially distributed and multiple sites must be observed within a limited time window. Single-robot or indoor exploration is often insufficient for such missions. Multi-UAV systems offer a promising way to alleviate this bottleneck through parallel exploration and distributed sensing. Nevertheless, coordinated question-driven evidence collection and aggregation across outdoor UAV teams remain underexplored.

To bridge this gap, we introduce \textbf{SwarmEQA}, a benchmark for multi-UAV EQA in large-scale outdoor environments. SwarmEQA contains 47 large-scale outdoor scenes simulated with AirSim~\cite{shah2018airsim}, together with 2,192 manually annotated unique EQA tasks, as illustrated in Fig.~\ref{fig:intro}. A scalable pipeline for generating multi-UAV reference trajectories converts these annotations into multi-UAV EQA episodes, enabling the same task annotations to be instantiated as a group of episodes with team sizes ranging from $1$ to $N$ UAVs. Using this pipeline, we instantiate 13,152 episodes for teams ranging from $1$ to $6$ UAVs. SwarmEQA thus provides a unified testbed for studying coordinated exploration, evidence aggregation, and efficient question answering with outdoor UAV teams.

In practice, multi-UAV EQA introduces two coupled challenges beyond its single-agent counterpart. The first is \emph{cross-agent context modeling}. Question-relevant evidence is distributed across time, viewpoints, and agents, while the observation history grows with exploration length and team size. The team must integrate repeated observations of the same entity~\cite{wu2026beyond}, distinguish visually similar but distinct entities~\cite{DBLP:journals/iet-cvi/WangWSZGJ24,Wang_2025_CVPR}, and retain evidence that supports both team-level action decision-making and answer generation~\cite{kim2026maegoqa,Zhang2025GMemory}. The second is \emph{multi-agent decision-making}. This is a long-horizon planning problem~\cite{nayak2024llamar,Geng2025L2M2,Salt2025HierarchicalMARLUAV} with a large action space~\cite{Chiun2025MARVEL}. Using the collected evidence, an $N$-UAV team must determine each UAV's next action, allocate search effort across agents, and decide when collected evidence is sufficient to stop and answer~\cite{ren2024exploreuntilconfident,Ginting2025EnterMindPalace}, while minimizing mission makespan. More importantly, the above challenges are coupled because exploration determines what evidence is acquired, while the accumulated evidence guides subsequent decisions~\cite{Chen2026MACROLLM,Zeng2026AirGroundVLN}.

To address these challenges, we propose \textbf{SurveyCorps}, a learning-based baseline built on Qwen3.5-4B~\cite{qwen3.5} under a centralized framework. For cross-agent context modeling, a fixed-size bank of memory is shared across the team and recurrently updated with observations from all UAVs, integrating question-relevant evidence across agents, viewpoints, and time without retaining full observation histories. For multi-agent decision-making, a shared Flow-DiT~\cite{pi_0} action head jointly predicts all UAVs' actions based on agent features that model inter-agent dependencies. A team-level stop head pools the updated memory to determine whether sufficient evidence has been collected, coupling coordinated exploration with answer-time termination. We train SurveyCorps using Supervised Fine-Tuning (SFT)~\cite{hu2022lora,ouyang2022training,chung2022scaling} followed by Group Relative Policy Optimization (GRPO)~\cite{shao2024deepseekmath,deepseekai2025deepseekr1}, with a team-level reward that trades off answer quality against mission makespan. Our contributions are summarized as follows:
\begin{itemize}
    \item \textbf{SwarmEQA benchmark.} We introduce a large-scale outdoor multi-UAV EQA benchmark with 47 AirSim-based scenes and 2,192 manually annotated EQA tasks. Its scalable automatic episode-instantiation pipeline supports configurable team sizes and instantiates 13,152 episodes for teams of 1--6 UAVs.

    \item \textbf{SurveyCorps baseline.} We develop a centralized baseline that integrates cross-agent evidence through shared recurrent memory, jointly predicts multi-UAV actions conditioned on this memory, and generates the final answer. A team-level GRPO objective then optimizes answer quality and mission makespan.

    \item \textbf{Empirical study.} We systematically evaluate multiple baselines on SwarmEQA and show that our training-based baseline outperforms the strongest prior active baseline, establishing a strong reference for future research.
\end{itemize}

\section{Related Work}
\label{sec:related_work}

Multi-UAV systems have advanced autonomous navigation and collaborative perception through decentralized planning and multi-agent sensing~\cite{zhou2021egoswarm,zhou2022swarmwild,feng2024u2udata,feng2025u2udataplus}. Recent work has further introduced language-driven coordination, including dual-altitude collaborative navigation~\cite{wu2025aeroduo,song2026conavuav}, LLM-based mission planning~\cite{zhang2026multiuavplat,li2026intentdriven,lou2026aeroweaver}, and multimodal LLM-based multi-drone control~\cite{park2026dronecats}. For question answering, AirCopBench evaluates collaborative perception and reasoning over pre-collected multi-view UAV observations~\cite{Zha2026AirCopBench}, while MCPA allocates uplink power to maximize memory quality~\cite{li2026mcpa}. These works all treat the observations as already collected and optimize what to transmit, aggregate, or reason over. SwarmEQA instead formulates multi-UAV coordination as closed-loop question-driven evidence acquisition, joint planning, and team-level termination.

EQA requires agents to actively explore environments and gather question-relevant evidence before answering~\cite{das2018eqa}. Early benchmarks focused on single ground robots in indoor scenes with template-generated questions~\cite{das2018eqa,Wijmans2019MP3D,yu2019mteqa}, while OpenEQA and EXPRESS-Bench introduced open-vocabulary questions and stronger evaluation of exploration and evidence grounding~\cite{majumdar2024openeqa,jiang2025expressbench}. Other methods improved EQA through semantic mapping, compact scene memory, and calibrated termination~\cite{ren2024exploreuntilconfident,zhai2025memoryeqa,Yuan2026PredEQA}. Aerial EQA has extended this problem to outdoor environments. CityEQA studies question answering at city scale~\cite{Zhao2025CityEQA}, ScoutVLA emphasizes fine-grained viewpoint refinement~\cite{Lu2026ScoutVLA}, and ActiveFly connects question reasoning with observation planning and UAV control~\cite{Zhang2026ActiveFly}. Nevertheless, these approaches remain single-agent, leaving cross-agent evidence integration and multi-agent exploration unaddressed.

Closely related work has explored multi-agent EQA in indoor environments. Multi-agent IQA coordinates multiple agents through next-viewpoint planning and shared structural and semantic memories~\cite{tan2020multiagentiqa}. CommCP studies multi-agent multi-task EQA with calibrated natural-language communication between heterogeneous robots~\cite{zhang2026commcp}. In contrast, SwarmEQA targets large-scale outdoor scenes where a UAV team collaboratively explores the environment and answers a given question with collected distributed evidence. SurveyCorps accordingly integrates observations from all UAVs into a bounded shared memory and jointly models next-pose generation and evidence-based termination.

\section{SwarmEQA Benchmark}
\label{sec:benchmark}

In this section, we first formulate the multi-UAV EQA task, then describe the benchmark construction pipeline, and finally present benchmark comparisons and analyze question diversity, multi-UAV exploration characteristics, and dataset splits.

\subsection{Task Definition}
\label{sec:task_definition}
\paragraph{Task Formulation}
SwarmEQA considers collaborative EQA with a team of unmanned aerial vehicles (UAVs) in large-scale outdoor environments. Given a natural-language question, the UAV team actively explores the environment to acquire relevant visual evidence and generate an answer.

An episode is defined as \((\mathcal{E}, Q, \mathcal{X}_0, A_{\mathrm{ref}}, \tau_{\mathrm{ref}})\), where \(\mathcal{E}\) denotes the environment, \(Q\) is the question given to the multi-UAV system, and \(\mathcal{X}_0\) is the initial pose set of \(N\) UAVs. \(A_{\mathrm{ref}}\) and \(\tau_{\mathrm{ref}}\) are the reference answer and the reference team trajectory, respectively. Specifically, a team-level trajectory \(\tau=\{\mathcal{X}_t\}_{t=0}^{T_{\mathrm{end}}}\), where \(\mathcal{X}_t=\{\mathbf{x}_t^{(i)}\}_{i=1}^{N}\) is the reference team pose set at step \(t\) and \(T_{\mathrm{end}}\) is the final exploration step. $\mathbf{x}_t^{(i)}=(x_t^{(i)},y_t^{(i)},z_t^{(i)},\psi_t^{(i)})^\top$ is the 4-DoF camera pose of UAV \(i\).

At decision step \(t\), the multi-UAV system obtains RGB observations $\mathcal{V}_t=\{V_t^{(i)}\}_{i=1}^{N}$ and relative poses $\tilde{\mathcal{X}}_t=\{\tilde{\mathbf{x}}_t^{(i)}\}_{i=1}^{N}$. \(\tilde{\mathbf{x}}_t^{(i)}\) consists of its position relative to the team's mean initial position \((\bar{x}_0,\bar{y}_0,\bar{z}_0)^\top\) and its global heading \(\psi_t^{(i)}\):
\begin{equation}
\begin{aligned}
\tilde{\mathbf{x}}_t^{(i)}=(x_t^{(i)}-\bar{x}_0,\; y_t^{(i)}-\bar{y}_0,\; z_t^{(i)}-\bar{z}_0,\; \psi_t^{(i)})^\top.
\end{aligned}
\end{equation}
Let \(\mathcal{H}_t\) denote the observations and interaction history available to the team up to step \(t\). The team policy \(\pi\) outputs a joint action set \(\mathcal{A}_t\) and a shared binary stopping flag \(b_t\):
\begin{equation}
\pi(Q,\mathcal{H}_t)=(\mathcal{A}_t,b_t),\ 
\mathcal{A}_t=\{\mathbf{a}_t^{(i)}\}_{i=1}^{N},
\ 
b_t\in\{0,1\},
\end{equation}
where \(\mathbf{a}_t^{(i)}=(\Delta x_t^{(i)},\Delta y_t^{(i)},\Delta z_t^{(i)},\hat{\psi}_t^{(i)})^\top\) specifies the desired position displacement and global heading of UAV \(i\). Exploration terminates when \(b_t=1\) or \(t\) reaches the maximum step budget \(T_{\max}\). The system then generates a predicted free-form answer
\(\hat{A}=f_{\mathrm{QA}}(Q,\mathcal{H}_{T_{\mathrm{end}}})\),
where \(f_{\mathrm{QA}}\) is the answer generation function.

\paragraph{Evaluation Protocol}
Answer quality is the primary indicator of EQA task success. We measure it with LLM-judged Answer Accuracy (AA), which normalizes a $0$--$4$ judge score to $[0,1]\times100\%$. We use the maximum individual trajectory length across the UAV team $L_{\max}$ as a reproducible proxy of mission makespan. Full interpretations of the metrics are given in \cref{sec:eval_protocol} of the Supplementary Material.

\begin{figure*}[t]
    \centering
    \includegraphics[width=\textwidth]{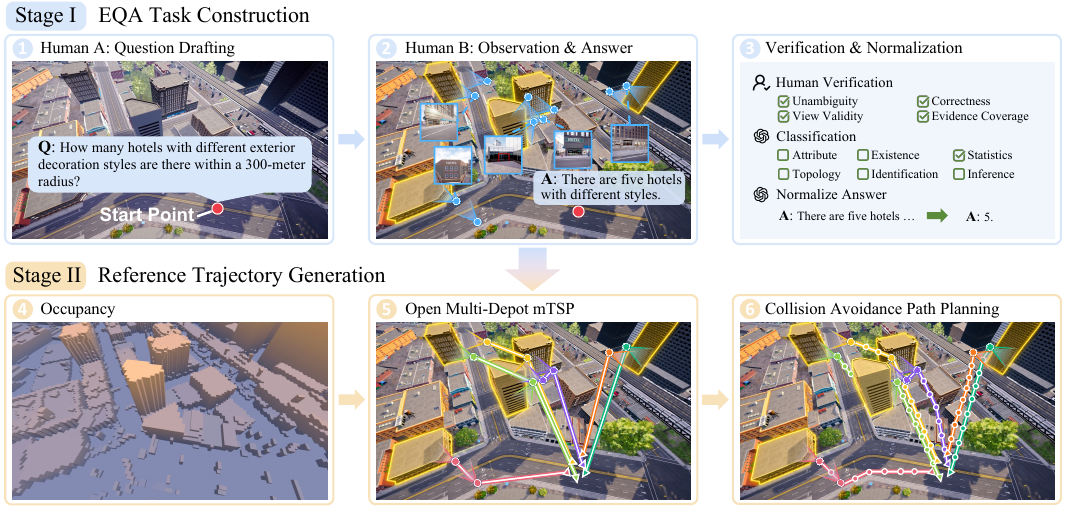}
\caption{\textbf{SwarmEQA construction pipeline.}
Top: human-in-the-loop EQA task annotation, verification, and LLM normalization. Bottom: 3D occupancy construction, mTSP key-pose assignment, and collision-free multi-UAV reference path planning.}
\label{fig:dataset_pipeline}
\end{figure*}

\subsection{Benchmark Construction}
\label{sec:benchmark_construction}

We construct SwarmEQA using 47 large-scale outdoor environments built in Unreal Engine 4 (UE4)~\cite{epicgames2026unrealengine} and simulated with AirSim~\cite{shah2018airsim}. The provenance of the simulation scenes~\cite{liu2023aerialvln,EpicGames2024Fab,xiao2025uavon} is provided in the Supplementary Material \cref{sec:simulation_scenes}. As illustrated in Fig.~\ref{fig:dataset_pipeline}, the construction pipeline of each episode consists of two main components: EQA task construction and reference trajectory generation.

\paragraph{EQA Task Construction}
EQA task data are first annotated and verified by humans, and then normalized by GPT-6 Astra~\cite{openai2026gpt6astra}. First, an annotator selects a starting point in the simulation scene and drafts an unambiguous question that requires swarm exploration to answer. Another annotator annotates the key observation poses needed to answer the question, and writes the reference answer. After annotation, two additional human reviewers evaluate the data. If the data fails the review, it must be revised. For the verified task data, GPT-6 Astra~\cite{openai2026gpt6astra} classifies them into six predefined categories and normalizes the answer text into a compact expression. See the Supplementary Material \cref{sec:eqa_task_construction details} for details.

\paragraph{Reference Trajectory Generation}
For each environment, we construct a 3D voxel occupancy grid~\cite{nooruddin2003simplification} and inflate obstacles~\cite{LozanoPerez1983} by $0.55\,\mathrm{m}$ based on the AirSim~\cite{shah2018airsim} drone model. We retain the connected free-space component~\cite{rosenfeld1970connectivity,isenburg2009streaming} containing the largest number of annotated poses as the valid free space. The remaining key observation poses are projected onto their nearest valid free space locations. For each team size $N\in\{1,\ldots,6\}$, UAV starting poses are randomly sampled from navigable space near the annotated start center using fast Poisson disk sampling~\cite{bridson2007fast}. To assign key poses to UAVs and determine their visit order, we formulate this as a min--max open multi-depot multiple traveling salesman problem (mTSP) \cite{bektas2006mtsp,david2021multirobot}: each UAV starts from its own initial position and need not return to it, edge costs are pairwise Euclidean distances, and the objective is to minimize the longest route length. Since the problem is NP-hard~\cite{bektas2006mtsp}, we find routes for instances with at most 12 targets exactly via subset DP~\cite{held1962dynamic}, and for larger ones heuristically via greedy insertion, 2-opt~\cite{croes1958method}, and inter-route relocation. Consecutively assigned key poses are then connected using the Lazy Theta*~\cite{nash2010lazy} path planner, with A*~\cite{hart1968formal} as a timeout fallback. Path interpolation keeps adjacent waypoints within $15\,\mathrm{m}$. Finally we apply minor perturbations to augment individual poses. Poses are resampled if they are outside valid free space or the distance between any two poses is below $1.1\,\mathrm{m}$ at the same timestep to prevent drone collisions.

\begin{table*}[t]
\centering
\caption{\textbf{Comparison with representative EQA and multi-UAV benchmarks.} \textit{Active}: closed-loop exploration; \textit{FF Ans.}: free-form answers; \textit{Scalable}: configurable team sizes; ``--'': inapplicable.}
\label{tab:benchmarks}
\footnotesize
\setlength{\tabcolsep}{3.2pt}

\resizebox{\textwidth}{!}{%
\begin{tabular}{@{}llccccccccrrr@{}} 
\toprule
\textbf{Benchmark}
& \textbf{Environment}
& \textbf{Air/Ground}
& \textbf{Vision}
& \textbf{Language}
& \textbf{QA}
& \textbf{Active}
& \textbf{Multi-Agent}
& \shortstack{\textbf{FF Ans.}}
& \textbf{Scalable}
& $N_{\mathrm{agents}}$
& $N_{\mathrm{episodes}}$
& $N_{\mathrm{scenes}}$\\
\midrule

Multi-Agent IQA~\cite{tan2020multiagentiqa}
& AI2-THOR & Ground & $\checkmark$ & $\checkmark$ & $\checkmark$ & $\checkmark$ & $\checkmark$ & $\times$ & $\checkmark$
& 1--4 & 75,000 & 30 \\

MM-EQA~\cite{zhang2026commcp}
& Habitat & Ground & $\checkmark$ & $\checkmark$ & $\checkmark$ & $\checkmark$ & $\checkmark$ & $\times$ & $\checkmark$
& 2/3 & 420 & 90 \\

CityEQA-EC~\cite{Zhao2025CityEQA}
& EmbodiedCity & Air & $\checkmark$ & $\checkmark$ & $\checkmark$ & $\checkmark$ & $\times$ & $\checkmark$ & $\times$
& 1 & 1,412 & 1 \\

FG-EQA~\cite{Lu2026ScoutVLA}
& AirSim + Real & Air & $\checkmark$ & $\checkmark$ & $\checkmark$ & $\checkmark$ & $\times$ & $\checkmark$ & $\times$
& 1 & 41,000 & 9 \\

Air-EQA~\cite{Zhang2026ActiveFly}
& AirSim + Real & Air & $\checkmark$ & $\checkmark$ & $\checkmark$ & $\checkmark$ & $\times$ & $\times$ & $\times$
& 1 & 1,300 & 4\\

AirCopBench~\cite{Zha2026AirCopBench}
& CARLA + AirSim + Real & Air & $\checkmark$ & $\checkmark$ & $\checkmark$ & $\times$ & $\checkmark$ & $\times$ & $\times$
& 2/3/5/6 & 14,610 & 20 \\

HaL-13k~\cite{wu2025aeroduo}
& AirSim & Air & $\checkmark$ & $\checkmark$ & $\times$ & $\checkmark$ & $\checkmark$ & -- & $\times$
& 2 & 13,838 & 14 \\

U2UData+~\cite{feng2025u2udataplus}
& U2USim+ & Air & $\checkmark$ & $\times$ & $\times$ & $\checkmark$ & $\checkmark$ & -- & $\checkmark$
& 15 & 720 & 12 \\

MultiUAV-Plat~\cite{zhang2026multiuavplat}
& MultiUAV-Plat & Air & $\times$ & $\checkmark$ & $\times$ & $\checkmark$ & $\checkmark$ & -- & $\checkmark$
& 3--30 & 1,500 & 75 \\

CoNav-UAV~\cite{song2026conavuav}
& AirSim & Air & $\checkmark$ & $\checkmark$ & $\times$ & $\checkmark$ & $\checkmark$ & -- & $\times$
& 2 & 252 & 3 \\

DroneCATS~\cite{park2026dronecats}
& AirSim + Isaac Sim + Real & Air & $\checkmark$ & $\checkmark$ & $\times$ & $\checkmark$ & $\checkmark$ & -- & $\times$
& 1/2/4 & 256 & 6 \\

\midrule

\textbf{SwarmEQA (ours)}
& \textbf{AirSim}
& \textbf{Air}
& $\checkmark$
& $\checkmark$
& $\checkmark$
& $\checkmark$
& $\checkmark$
& $\checkmark$
& $\checkmark$
& \textbf{1--6}
& \textbf{13,152}
& \textbf{47} \\

\bottomrule
\end{tabular}
}
\end{table*}

\subsection{Dataset Analysis}
\label{sec:dataset_analysis}

\paragraph{Benchmark Comparison}
Table~\ref{tab:benchmarks} compares SwarmEQA with representative benchmarks. Prior EQA datasets either study indoor ground multi-agent settings~\cite{tan2020multiagentiqa,zhang2026commcp} or single-UAV outdoor exploration~\cite{Zhao2025CityEQA,Lu2026ScoutVLA,Zhang2026ActiveFly}. Aerial multi-agent QA benchmark~\cite{Zha2026AirCopBench} operates passively over pre-collected views and active multi-UAV benchmarks~\cite{wu2025aeroduo,feng2025u2udataplus,zhang2026multiuavplat,song2026conavuav,park2026dronecats} do not evaluate linguistic question answering. To the best of our knowledge, SwarmEQA is the first benchmark to unify multi-UAV system with active EQA.

\begin{figure}[t]
    \centering
    \includegraphics[width=\columnwidth]
    {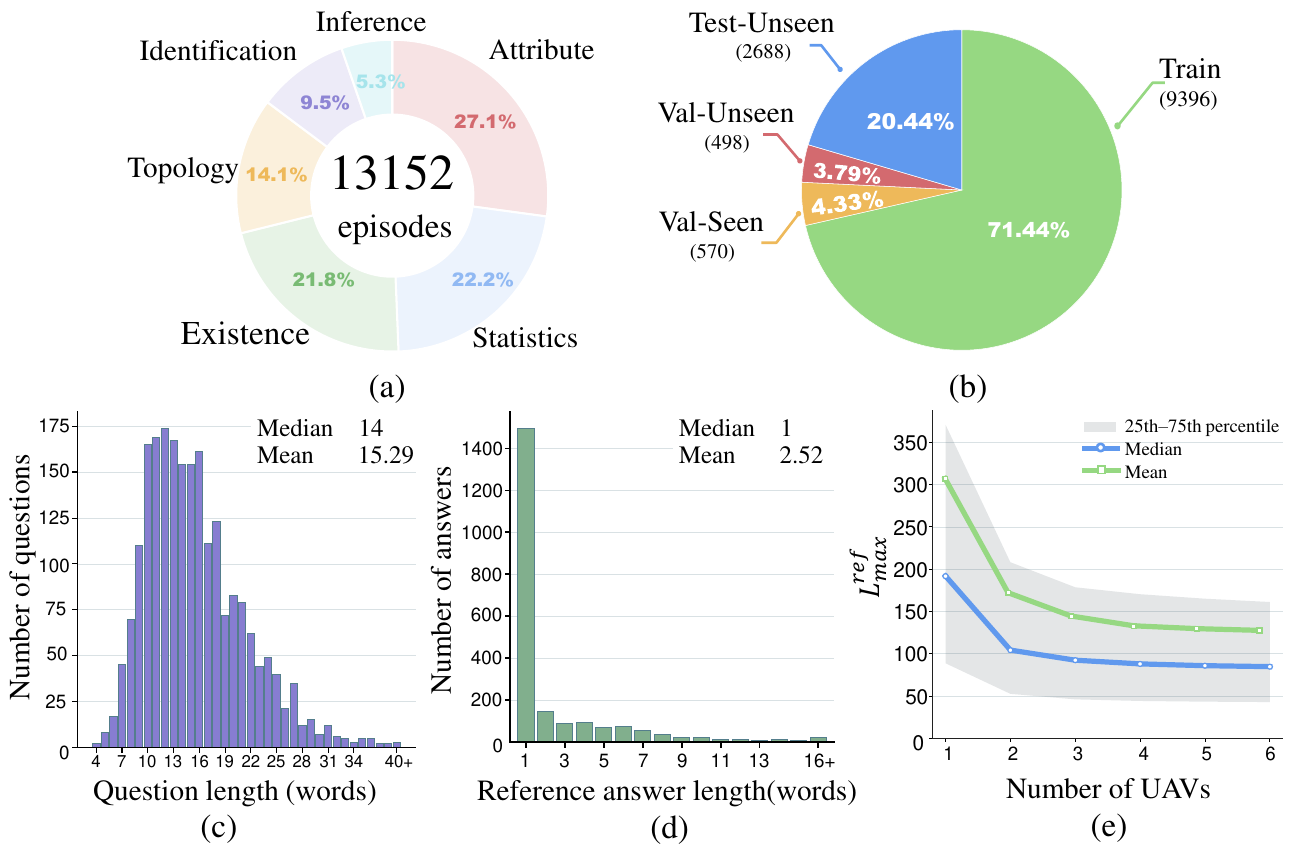}
        \caption{\textbf{SwarmEQA statistics.}
    Distributions of (a) question categories, (b) dataset splits, (c) question lengths, and (d) reference answer lengths, along with (e) reference maximum individual trajectory length $L_{\max}^{\mathrm{ref}}$ (m) across UAV team sizes.}
    \label{fig:dataset_statistics}
\end{figure}

\paragraph{Task Diversity}
SwarmEQA covers six task categories, as illustrated in Figs.~\ref{fig:intro} and~\ref{fig:dataset_statistics}(a). The representative examples in Fig.~\ref{fig:intro} illustrate that tasks in SwarmEQA may require spatially distributed evidence from multiple observation poses. Such tasks require agents to acquire and integrate complementary visual evidence to produce scene-grounded answers.

\paragraph{Dataset Splits}
SwarmEQA is divided into four splits as illustrated in Fig.~\ref{fig:dataset_statistics}(b). Train and Val-Seen share scenes but are isolated at the EQA-task level. Strict scene-level isolation is enforced across seen scenes (Train and Val-Seen), Val-Unseen, and Test-Unseen. Each split retains a comparable mix of question categories and team configurations, supporting consistent evaluation across different question categories and UAV team sizes.

\paragraph{Language Statistics}
Across the 2,192 EQA tasks, the question and answer annotations are free-form and have 1,929 unique words after deduplication. Specifically, the questions contain 1,621 unique words. The reference answers contain 995 unique words. There are 172 repeated questions and 162 of them have different answers, forming counterfactual samples~\cite{Pan2019QuestionConditioned,DBLP:conf/icml/GoyalWEBPL19,Chen_2020_CVPR}. The distributions illustrated in Fig.~\ref{fig:dataset_statistics}(c) and (d) indicate that SwarmEQA combines relatively concise reference answers with questions of varying linguistic complexity.

\paragraph{Reference Trajectory Characteristics}
Fig.~\ref{fig:dataset_statistics}(e) illustrates the variation in $L_{\max}^{\mathrm{ref}}$ with the number of UAVs, where $L_{\max}^{\mathrm{ref}}$ is the maximum individual trajectory length of the reference team trajectories. As the team size increases from 1 to 6 UAVs, the overall mean $L_{\max}^{\mathrm{ref}}$ decreases from $304.6\,\mathrm{m}$ to $127.2\,\mathrm{m}$, corresponding to a reduction of approximately $58.2\%$, while the median decreases from $191.6\,\mathrm{m}$ to $84.7\,\mathrm{m}$, representing a reduction of approximately $55.8\%$. As more UAVs participate, the team can distribute exploration workloads across agents, reducing $L_{\max}^{\mathrm{ref}}$ and thereby alleviating the exploration burden on individual UAVs. However, the reduction in $L_{\max}^{\mathrm{ref}}$ achieved by increasing the UAV team size exhibits diminishing marginal returns.

\begin{figure*}[t]
    \centering
    \includegraphics[width=\textwidth]{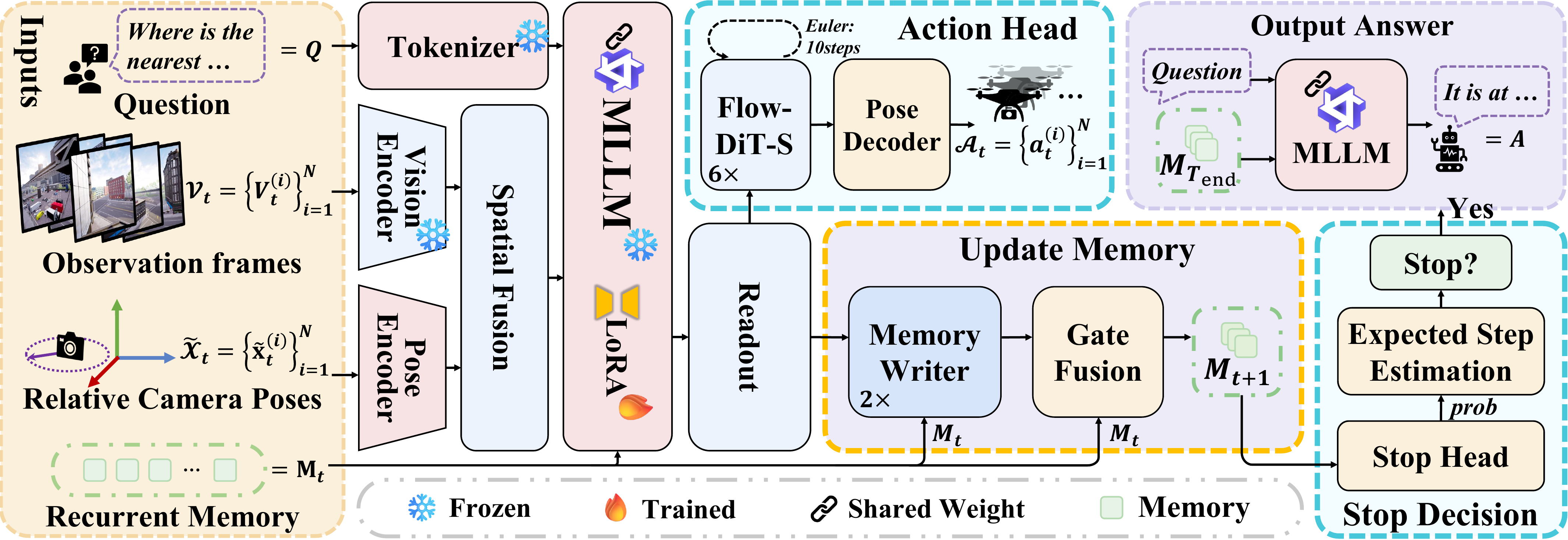}
    
\caption{\textbf{Overview of SurveyCorps.} Built on Qwen3.5-4B~\cite{qwen3.5}, SurveyCorps recurrently updates a fixed-size shared memory with multi-UAV observations, jointly predicts all UAVs' actions via a Flow-DiT~\cite{pi_0} head over readout features, and estimates team-level stopping from the pooled memory before decoding the final answer.}
\label{fig:surveycorps}

\end{figure*}

\section{Method}
\label{sec:Method}

We study the multi-UAV EQA setting defined in Sec.~\ref{sec:task_definition} and propose a baseline named \textbf{SurveyCorps}, as shown in Fig.~\ref{fig:surveycorps}. For cross-agent context modeling, SurveyCorps maintains a fixed-size shared recurrent memory. For multi-agent decision-making, it outputs joint multi-UAV actions and a team-level stop flag, both conditioned on the shared memory. The same multimodal backbone generates the final answer. The policy is trained by SFT~\cite{hu2022lora,ouyang2022training,chung2022scaling} on reference trajectories, followed by GRPO~\cite{shao2024deepseekmath,deepseekai2025deepseekr1} with a reward that weighs answer quality and mission makespan.

\subsection{Shared Recurrent Memory}
\label{sec:shared_memory}
The full history of team observations grows with both episode length and team size, making repeated processing costly and difficult to scale. SurveyCorps maintains a bounded memory $M_t\in\mathbb{R}^{k\times d}$ with $k$ learned slots and token hidden dimension $d$. At each step, the slots replace memory placeholders in the multimodal prompt, and the MLLM backbone processes the question and current observations conditioned on this state. 

For each UAV, the current relative camera pose $\tilde{\mathbf{x}}_t^{(i)}=(\tilde x_t^{(i)},\tilde y_t^{(i)},\tilde z_t^{(i)},\psi_t^{(i)})^\top$ is represented by its position relative to the episode origin and its yaw angle. Each value of the explicit positional features $(\tilde x_t^{(i)},\tilde y_t^{(i)},\tilde z_t^{(i)},\tilde r_{xy,t}^{(i)},\tilde r_{xyz,t}^{(i)})$ is transformed using a symlog~\cite{hafner2023mastering} mapping. Yaw is encoded as $(\sin{\psi_t^{(i)}},\cos{\psi_t^{(i)}})$, and the resulting features are projected to the backbone hidden dimension. Image tokens and pose features are then fused through a learned spatial-fusion module. A readout module then cross-attends~\cite{vaswani2017attention} to the backbone's hidden states to form an agent-wise readout feature $R_{t}\in\mathbb{R}^{N\times d}$ conditioned on the agent-wise pooled perceptual summary $P_{t}\in\mathbb{R}^{N\times d}$~\cite{lee2019set,jaegle2021perceiver}. Then $R_{t}$ and $P_{t}$ are concatenated and projected as current evidence $E_{t}\in\mathbb{R}^{N\times d}$. Each memory-writer block first applies self-attention among the memory slots $M_{t}$, then uses them as queries to cross-attend to  $E_{t}$, followed by a feedforward update~\cite{vaswani2017attention}. A learned gate~\cite{shi2026memoryvla} fuses the resulting candidate with $M_t$ to produce $M_{t+1}$. Thus, each step writes evidence from all active UAVs into one shared state, whose capacity remains fixed at $k$ across the episode. This recurrent update mechanism implicitly manages evidence relevance, autonomously retaining critical visual cues while discarding redundant observations. The state is initialized from learned slot embeddings at episode start.

\subsection{Joint Prediction}
\label{sec:joint_prediction}
SurveyCorps projects the agent-wise readout feature $R_{t}$ using a shared decoder. A Flow-DiT~\cite{pi_0} head attends to the mapped features across the agent dimension and predicts the joint action set $\mathcal{A}_t=\{\mathbf{a}_t^{(i)}\}_{i=1}^{N}$. The 5D training target contains symlog-encoded 3D displacement and a sine-cosine heading. Decoding maps it to position displacement and yaw. During training, flow matching interpolates between reference actions and Gaussian noise and supervises the corresponding velocity field~\cite{pi_0}. At inference, the head integrates the predicted field for a fixed number of steps. For batches with different team sizes, padded agent slots are excluded from cross-agent attention and the flow-matching loss. The action predictions are permutation-equivariant when the inputs are permuted consistently.

The team-level stop head attention-pools~\cite{lee2019set,jaegle2021perceiver} $M_{t+1}$ and maps the pooled state to a single stop probability $p_t$. The shared stop state therefore depends on the evidence written by the whole team. During GRPO rollout sampling, the stop action is sampled from its Bernoulli probability. Deterministic evaluation instead uses an online estimate of the expected stopping step. Let $p_j$ be the predicted stop probability at step $j$. Assuming the current probability $p_t$ remains constant for future steps, the estimate is
\begin{equation}
        \widehat{T}_t = \sum_{k=0}^{t-1}\prod_{j=1}^{k}(1-p_j) + \frac{1}{p_t}\prod_{j=1}^{t}(1-p_j),\ p_t>0.
    \label{eq:stop_tt}
\end{equation}
The empty product is one. If $p_t=0$, the estimate is $+\infty$. Stopping is then determined by $b_t=\mathbf 1\{t\geq\widehat{T}_t\}$.

At termination, the MLLM receives a prompt containing $Q$ and the final memory state $M_{T_{\mathrm{end}}}$, and generates a free-form answer $\hat{A}$ by autoregressively decoding from the language modeling head~\cite{qwen3.5}.

\subsection{Training Pipeline}
\label{sec:training_pipeline}
We adopt a two-stage training pipeline: SFT warms up the policy on reference trajectories, followed by GRPO to optimize episode-level outcomes beyond expert imitation. In the SFT stage, we jointly optimize a flow-matching velocity loss for Flow-DiT, a binary cross-entropy loss for team-level stopping, and a token-level cross-entropy loss for answer generation augmented with empty- and mismatched-memory regularization to mitigate memory overfitting (full loss formulations and weights are given in Supplementary Material~\cref{sec:implementation_details}).

In the subsequent GRPO stage, we train the action and answer branches separately for each episode $e$. The action branch collects a group of sampled rollouts together with the reference trajectory as an additional candidate, using the action reward:
\begin{equation}
    R_{\mathrm{act}}^{(e)} = \mathrm{AA}^{(e)} \cdot \Big( P_{\mathrm{long}}^{(e)} - P_{\mathrm{short}}^{(e)} \Big),
    \label{eq:grpo_reward_action_total}
\end{equation}
where $P_{\mathrm{long}}^{(e)}$ and $P_{\mathrm{short}}^{(e)}$ are designed to penalize excessively long and short paths, respectively, defined as follows:

\begin{equation}
    P_{\mathrm{long}}^{(e)} = \frac{L_{\max}^{\mathrm{ref},(e)}}{\max\big(L_{\max}^{(e)}, L_{\max}^{\mathrm{ref},(e)}\big)},
    \label{eq:penalty_long}
\end{equation}

\begin{equation}
    P_{\mathrm{short}}^{(e)} = \max\left(0, \lambda - \frac{L_{\max}^{(e)}}{L_{\max}^{\mathrm{ref},(e)}}\right).
    \label{eq:penalty_short}
\end{equation}

This reward function encourages the model to seek the path with highest possible $\mathrm{AA}^{(e)}$ within an appropriate maximum individual trajectory length interval \((\lambda L_{\max}^{\mathrm{ref},(e)}, L_{\max}^{\mathrm{ref},(e)})\), while penalizing blind guessing near the starting point and redundant exploration. The rollout-level advantage derived from the reward is assigned to each valid per-UAV movement action and the shared stop decision at every step of that rollout.

The answer branch selects the final memory of the rollout with highest action reward to condition a group of sampled answers, each scored independently with AA as the answer reward. The answer group also includes the reference answer. Answer rewards are standardized within the group to obtain token-level answer advantages.

\begin{table*}[t]
\centering
\caption{\textbf{Main results on SwarmEQA Test-Unseen ($N\in\{1,\ldots,6\}$ and Overall).} Passive/active agents use reference/policy-generated trajectories, respectively. \textbf{Bold} marks the best non-human result per column among passive/active agents.}
\label{tab:main_results}
\footnotesize
\setlength{\tabcolsep}{3.2pt}
\resizebox{\textwidth}{!}{%
\begin{tabular}{@{}l*{14}{c}@{}}
\toprule
\textbf{Method}
& \multicolumn{2}{c}{\textbf{$N=1$}}
& \multicolumn{2}{c}{\textbf{$N=2$}}
& \multicolumn{2}{c}{\textbf{$N=3$}}
& \multicolumn{2}{c}{\textbf{$N=4$}}
& \multicolumn{2}{c}{\textbf{$N=5$}}
& \multicolumn{2}{c}{\textbf{$N=6$}}
& \multicolumn{2}{c}{\textbf{Overall}} \\
\cmidrule(lr){2-3}\cmidrule(lr){4-5}\cmidrule(lr){6-7}\cmidrule(lr){8-9}\cmidrule(lr){10-11}\cmidrule(lr){12-13}\cmidrule(lr){14-15}
& \textbf{AA $\uparrow$} & \textbf{$L_{\max}$}
& \textbf{AA $\uparrow$} & \textbf{$L_{\max}$}
& \textbf{AA $\uparrow$} & \textbf{$L_{\max}$}
& \textbf{AA $\uparrow$} & \textbf{$L_{\max}$}
& \textbf{AA $\uparrow$} & \textbf{$L_{\max}$}
& \textbf{AA $\uparrow$} & \textbf{$L_{\max}$}
& \textbf{AA $\uparrow$} & \textbf{$L_{\max}$} \\
\midrule
\multicolumn{15}{@{}l@{}}{\textbf{Passive Agents}} \\
\midrule
Passive Human & 73.21 & 431.73
& 72.81 & 245.29
& 73.21 & 200.90
& 70.74 & 179.42
& 76.86 & 174.52
& 74.05 & 171.90
& 73.48 & 233.96 \\
Blind LLM~\cite{majumdar2024openeqa} & 29.63 & --
& 29.58 & --
& 29.19 & --
& 29.41 & --
& 29.52 & --
& 29.58 & --
& 29.48 & -- \\
Socratic LLM~\cite{majumdar2024openeqa} & 44.59 & 431.73
& 44.14 & 245.29
& 41.18 & 200.90
& 44.08 & 179.42
& 42.69 & 174.52
& 41.24 & 171.90
& 42.99 & 233.96 \\
Multi-Frame VLM~\cite{majumdar2024openeqa} & \textbf{50.89} & 431.73
& \textbf{48.21} & 245.29
& \textbf{50.45} & 200.90
& \textbf{48.94} & 179.42
& \textbf{50.56} & 174.52
& \textbf{48.72} & 171.90
& \textbf{49.70} & 233.96 \\
\midrule
\multicolumn{15}{@{}l@{}}{\textbf{Active Agents}} \\
\midrule
Active Human & 77.25 & 645.37
& 71.17 & 208.68
& 76.66 & 182.80
& 72.83 & 200.12
& 77.80 & 211.62
& 73.41 & 141.44
& 74.85 & 265.00 \\
RE~\cite{jiang2025expressbench} & 34.32 & 76.36
& 35.16 & 45.33
& 35.66 & 41.29
& 33.04 & 29.57
& 33.48 & 27.58
& 34.26 & 26.19
& 34.32 & 41.05 \\
FBE~\cite{DBLP:conf/cira/Yamauchi97,jiang2025expressbench} & 32.87 & 54.30
& 34.43 & 67.24
& 34.32 & 62.56
& 33.82 & 51.93
& 35.44 & 46.55
& 34.99 & 41.38
& 34.31 & 53.99 \\
Active Multi-Frame VLM~\cite{Ginting2025EnterMindPalace} & 35.21 & 503.02
& 34.10 & 978.65
& 34.93 & 521.05
& 34.93 & 411.80
& 35.38 & 219.68
& 33.15 & 264.56
& 34.62 & 483.13 \\
PredEQA~\cite{Yuan2026PredEQA} & 27.40 & 2.54
& -- & --
& -- & --
& -- & --
& -- & --
& -- & --
& -- & -- \\
CityEQA~\cite{Zhao2025CityEQA} & 15.68 & 11.02
& -- & --
& -- & --
& -- & --
& -- & --
& -- & --
& -- & -- \\
ActiveFly-OpenVLA~\cite{Zhang2026ActiveFly,kim2024corl-openvla} & 28.43 & 12.85
& -- & --
& -- & --
& -- & --
& -- & --
& -- & --
& -- & -- \\
ActiveFly-Pi0.5~\cite{Zhang2026ActiveFly,black2025corl-visionlanguageaction} & 29.61 & 28.24
& -- & --
& -- & --
& -- & --
& -- & --
& -- & --
& -- & -- \\
\textbf{SurveyCorps (Ours)} & \textbf{36.16} & 219.38
& \textbf{36.33} & 117.30
& \textbf{37.05} & 89.34
& \textbf{36.55} & 80.13
& \textbf{36.44} & 78.32
& \textbf{36.94} & 72.20
& \textbf{36.58} & 109.44 \\
\bottomrule
\end{tabular}%
}
\end{table*}

\section{Experiments}
\label{sec:experiments}

We evaluate SurveyCorps on SwarmEQA in terms of answer quality, mission makespan, component contribution, and generalization across team sizes.

\subsection{Experimental Setup}
\label{sec:exp_setup}
We use the Train split for optimization, Val-Seen for in-distribution model selection, Val-Unseen for held-out-scene validation, and Test-Unseen for final reporting. The SFT stage uses GPT-6 Astra~\cite{openai2026gpt6astra} to generate two rewrites for each unique training QA pair, tripling the number of QA variants per training group, while validation and test data remain unchanged and GRPO stage uses only original training QA pairs. LLM-judged metrics AA use Qwen3.8-27B-FP8~\cite{qwen38} as the evaluator, with the same prompt for all methods. Results are reported separately for team sizes $N\in\{1,\ldots,6\}$ and as an aggregate over all test episodes. Some methods are only applicable to single-UAV episodes and are therefore evaluated only on the single-UAV ($N=1$) subset. Methods are tested under a default step number constraint $T_{\max}=200$. Each predicted pose of the controlled drones is required to be in valid free space. The environment rejects any movement that brings drones too close to one another or into occupied space.

SurveyCorps uses Qwen3.5-4B~\cite{qwen3.5} with a frozen backbone and LoRA adaptation~\cite{hu2022lora}, 64 memory slots, two memory-writer layers, and truncated backpropagation through 8 steps. The action and answer branches of GRPO share the same group size of $G=4+1$, consisting of four sampled rollouts and one reference trajectory or answer. $\lambda$ in $R_{\mathrm{act}}^{(e)}$ is $0.2$. We train SurveyCorps for one SFT epoch and then 30 GRPO optimization steps. Checkpoints are selected on the validation set and Test-Unseen is reserved for final evaluation. More training details are presented in Supplementary Material~\cref{sec:more_experimental_analysis}.

\subsection{Baselines}
\label{sec:baselines}
We test multiple passive and active agent baselines. All the automated baselines use the same Qwen3.5-4B to ensure fair evaluation scores. \textit{Passive agents} are QA agents that do not actively output actions and answer questions based on passively received information. \textbf{Blind LLM}~\cite{majumdar2024openeqa} is only given a question and the LLM must guess the answer without any observation. \textbf{Socratic LLM}~\cite{majumdar2024openeqa} is given the text description of each observation frame. \textbf{Multi-Frame VLM}~\cite{majumdar2024openeqa} directly receives the RGB observation frames captured along the multi-UAV trajectories. 
The frames given to the frame-based passive agents are all captured along the same reference trajectories. 

\textit{Active agents} are EQA agents that actively output actions to explore the environment and collect evidence to answer questions. In \textbf{Random Exploration (RE)}~\cite{jiang2025expressbench}, each UAV randomly selects a displacement within $15\,\mathrm{m}$ and a heading at each step. In \textbf{Frontier-Based Exploration (FBE)}~\cite{DBLP:conf/cira/Yamauchi97,jiang2025expressbench}, the multi-UAV system uses the k-means~\cite{macqueen1967kmeans} and Hungarian algorithm~\cite{kuhn1955hungarian} to assign each UAV to a frontier point at each step. \textbf{Active Multi-Frame VLM}~\cite{Ginting2025EnterMindPalace} lets the VLM determine the movement of each UAV at each step with the same inputs as Multi-Frame VLM. The stopping times of RE, FBE, and Active Multi-Frame VLM are determined by the VLM and answers are generated by Multi-Frame VLM. 

We reimplemented the above baselines to adapt them to our multi-agent benchmark. Due to context length limitations, each above baseline takes at most 60 frames as input at each step. The initial and final frames of each trajectory are always included, while the remaining images are randomly selected from the middle of the trajectories. The implementation details of them are provided in the Supplementary Material~\cref{sec:baseline_details}.  For the specific single-agent baselines \textbf{PredEQA}~\cite{Yuan2026PredEQA}, \textbf{CityEQA}~\cite{Zhao2025CityEQA} and \textbf{ActiveFly}~\cite{Zhang2026ActiveFly}, we use their official implementations. For \textbf{Passive/Active Human} baseline, we recruited three human volunteers to perform the episodes on a specially designed multi-UAV interaction interface, and report the average of their scores.

\begin{table}[t]
\centering
\caption{\textbf{Multi-UAV mission acceleration by SurveyCorps.} \textit{Speedup} is calculated relative to $N=1$. \textit{\% of ideal} measures the actual speedup relative to ideal linear speedup.}
\label{tab:acceleration}
\footnotesize
\setlength{\tabcolsep}{4pt}
\begin{tabular*}{\columnwidth}{@{\extracolsep{\fill}}ccccc@{}}
\toprule
\textbf{$N$} & \textbf{AA $\uparrow$} & \textbf{$L_{\max}$ $\downarrow$} & \textbf{Speedup $\uparrow$} & \textbf{\% of ideal $\uparrow$} \\
\midrule
1 & 36.16 & 219.38 & 1.00$\times$ & 100.00 \\
2 & 36.33 & 117.30 & 1.87$\times$ & 93.51 \\
3 & 37.05 & 89.34  & 2.46$\times$ & 81.85 \\
4 & 36.55 & 80.13  & 2.74$\times$ & 68.45 \\
5 & 36.44 & 78.32  & 2.80$\times$ & 56.02 \\
6 & 36.94 & 72.20  & 3.04$\times$ & 50.64 \\
\bottomrule
\end{tabular*}
\end{table}

\subsection{Main Results}
\label{sec:main_results}

Table~\ref{tab:main_results} compares passive and active agents on Test-Unseen across $N\in\{1,\ldots,6\}$ and overall episodes. SurveyCorps consistently outperforms the training-free active baselines. However, it remains behind the passive Socratic LLM, Multi-Frame VLM and Human. This gap indicates that collecting observations through an active policy remains a major challenge. The passive baseline results are upper-bound-style references rather than matched active comparisons, since they use observations from reference trajectories.

Parallel exploration alleviates the burden on each individual UAV. As $N$ increases, it substantially shortens the longest individual trajectory. This trend is generally observed across all active baselines. Taking SurveyCorps as an example, \(L_{\max}\) decreases monotonically as \(N\) increases, while AA remains broadly stable (Table~\ref{tab:acceleration}). This trend also exhibits diminishing marginal returns. The reduction in \(L_{\max}\) achieved by each additional UAV becomes progressively smaller as \(N\) grows.

AA does not always increase with \(N\) and sometimes even decreases. A similar non-monotonic AA pattern is also observed in the passive baselines. This may be due to the greater difficulty of cross-agent context aggregation. In addition, the active baselines also face challenges in multi-agent planning. More experimental analyses are provided in Supplementary Material~\cref{sec:more_experimental_analysis}.

\begin{table}[t]
\centering
\caption{\textbf{Ablations of SurveyCorps on Test-Unseen, aggregated over team sizes.}}
\label{tab:ablation}
\footnotesize
\setlength{\tabcolsep}{3.2pt}
\begin{tabular*}{\columnwidth}{@{\extracolsep{\fill}}lccc@{}}
\toprule
\textbf{Variant} & \textbf{AA $\uparrow$} & \textbf{$\Delta$AA} & \textbf{$L_{\max}$} \\
\midrule
w/o memory & 35.17 & $-1.41$ & 101.82 \\
w/o GRPO & 26.20 & $-10.38$ & 61.11 \\
$R_{\mathrm{act}}^{(e)} = \mathrm{AA}^{(e)} \cdot P_{\mathrm{long}}^{(e)}$ & 34.49 & $-2.09$ & 10.36 \\
$R_{\mathrm{act}}^{(e)} = \mathrm{AA}^{(e)}$ & 34.23 & $-2.35$ & 303.59 \\
$b_t \sim \mathrm{Bernoulli}(p_{t})$ & 36.54 & $-0.04$ & 104.84 \\
\textbf{Full SurveyCorps} & \textbf{36.58} & -- & 109.44 \\
\bottomrule
\end{tabular*}
\end{table}

\subsection{Ablation Studies}
\label{sec:ablations}

We ablate the recurrent memory, GRPO, action reward function, and stop decision mechanism, as shown in Table~\ref{tab:ablation}. We remove the memory while retaining the final observations for action and answer. The results suggest that modeling cross-agent historical context contributes to task completion. Removing GRPO substantially weakens answer quality, indicating that behavior-cloning the reference trajectories and answers alone does not fully optimize episode-level outcomes. The model benefits from GRPO by optimizing the trajectory and answer rewards and exposing the policy to its own rollouts. The reward variants further show that only long path penalization can lead to premature termination, whereas removing the path penalty encourages unnecessarily long exploration. Finally, we replace the stop decision mechanism with Bernoulli sampling and find that it only causes a slight degradation in AA. Nevertheless, it leads to unstable stopping times (standard deviation 24.1 vs. 15.0 steps with expected stopping).

\section{Conclusion}
\label{sec:conclusion}

We introduced SwarmEQA, a benchmark for multi-UAV EQA with episodes of 1--6 UAVs. We also proposed SurveyCorps, a centralized learning-based baseline that integrates cross-agent evidence through shared recurrent memory and jointly predicts multi-agent actions, team-level stopping, and answer generation. SwarmEQA enables controlled analysis of answer quality and mission makespan across team sizes, providing a testbed for coordinated outdoor embodied question answering.

\section*{LLM Usage Statement}
We used GPT-6 Astra to post-process the manually annotated data. We used Qwen3.5-4B and Qwen3.8-27B-FP8 in the experiments. We used Codex and GPT-6 Astra to assist with code development, figure refinement and paper writing (including editing and grammar). The core ideas and main architecture were designed by the human authors, who carefully reviewed and verified AI-assisted content and take full responsibility for the manuscript.

{
    \small
    \bibliographystyle{ieeenat_fullname}
    \bibliography{main}
}

\clearpage
\setcounter{page}{1}
\maketitlesupplementary
\setcounter{section}{0}
\renewcommand{\thesection}{\Alph{section}}

\section{Evaluation Protocol}
\label{sec:eval_protocol}

This section gives the complete metric definitions underlying
\cref{sec:task_definition} of the main paper.

Following prior work~\cite{majumdar2024openeqa,jiang2025expressbench}, we evaluate answer quality using LLM-judged Answer Accuracy (AA) with Prompt~\ref{prm:answer_accuracy}. For episode \(e\), the judge assigns a score \(\delta^{(e)} \in \{0,1,2,3,4\}\) and normalizes it to \([0,1]\):
\begin{equation}
    \mathrm{AA}^{(e)} = \frac{\delta^{(e)}}{4}\times 100\%.
    \label{eq:answer_accuracy}
\end{equation}

To assess the reliability of the LLM judge, we randomly sampled 200 real responses and computed the Pearson correlation coefficient between the scores produced by Qwen3.8-27B-FP8 and human ratings, obtaining \(r=0.91\). This indicates a strong positive correlation with human evaluation.

To evaluate team-level exploration cost, we focus on the mission makespan. Since wall-clock runtime is sensitive to simulator and hardware load, we instead report the maximum individual trajectory length across the UAV team as a reproducible proxy for mission makespan:
\begin{equation}
    L_{\max}^{(e)} = \max_{1\leq i\leq N}
    \sum_{t=0}^{T_{\mathrm{end}}^{(e)}-1}
    \left\|\mathbf{p}_{t+1}^{(e,i)}-\mathbf{p}_{t}^{(e,i)}\right\|_2,
    \label{eq:team_path_length}
\end{equation}
where \(\mathbf{p}_t^{(e,i)}=(x_t^{(e,i)},y_t^{(e,i)},z_t^{(e,i)})^\top\) is the 3D position component of the 4-DoF pose $\mathbf{x}_t^{(e,i)}$. Under the assumption that the UAVs fly at a constant speed, each trajectory length is proportional to the corresponding flight time or mission makespan. Consequently, \(L_{\max}^{(e)}\) is proportional to the mission makespan. However, \(L_{\max}\) must be considered jointly with other metrics (e.g., AA) rather than in isolation. This is because if some methods achieve the shortest \(L_{\max}\) by simply refusing to explore, they clearly should not be regarded as state of the art.

For a split containing \(N_{\mathrm{e}}\) episodes, each reported metric is obtained by averaging its episode-level values:
\begin{equation}
\begin{split}
    M = \frac{1}{N_{\mathrm{e}}} \sum_{e=1}^{N_{\mathrm{e}}} M^{(e)}, & M \in \{\mathrm{AA},L_{\max}\}.
\end{split}
\label{eq:aggregate_metrics}
\end{equation}

\section{More Dataset Details}
\label{sec:more_dataset_details}

\begin{table}[t]
\centering
\caption{\textbf{The simulation scenes in SwarmEQA.}
The 47 scenes are grouped by split. Train/Val-Seen scenes share environments but contain disjoint EQA tasks.}
\label{tab:simulation_scene_provenance}
\footnotesize
\setlength{\tabcolsep}{3pt}
\begin{tabular*}{\columnwidth}{@{\extracolsep{\fill}}llr@{}}
\toprule
\textbf{Split} & \textbf{Scene (Source/Name)} & \textbf{Episodes} \\
\midrule
\textbf{Train/Val-Seen} & \texttt{AirVLN/env\_4} & 816  \\
 & \texttt{AirVLN/env\_5} & 204  \\
 & \texttt{AirVLN/env\_6} & 720  \\
 & \texttt{AirVLN/env\_9} & 420  \\
 & \texttt{AirVLN/env\_10} & 360  \\
 & \texttt{AirVLN/env\_12} & 414  \\
 & \texttt{AirVLN/env\_14} & 336  \\
 & \texttt{AirVLN/env\_16\_1} & 660  \\
 & \texttt{AirVLN/env\_16\_2} & 366  \\
 & \texttt{AirVLN/env\_18} & 414  \\
 & \texttt{AirVLN/env\_20} & 264  \\
 & \texttt{EpicFab/indian\_city} & 138 \\
 & \texttt{EpicFab/Japanese\_Village} & 204  \\
 & \texttt{EpicFab/lowpoly\_city} & 480  \\
 & \texttt{EpicFab/MeatFactory} & 468  \\
 & \texttt{EpicFab/Middle\_age} & 180  \\
 & \texttt{EpicFab/Middle\_east} & 198 \\
 & \texttt{EpicFab/New\_YorkCity} & 288  \\
 & \texttt{EpicFab/NYC\_East\_Village} & 162  \\
 & \texttt{EpicFab/SanFrancisco1} & 360  \\
 & \texttt{EpicFab/SanFrancisco2} & 360  \\
 & \texttt{EpicFab/SanFrancisco3} & 240  \\
 & \texttt{EpicFab/SanFrancisco4} & 330  \\
 & \texttt{EpicFab/SanFrancisco5} & 186  \\
 & \texttt{EpicFab/SanFrancisco6} & 180  \\
 & \texttt{EpicFab/SanFrancisco7} & 120  \\
 & \texttt{EpicFab/Street\_NY} & 126 \\
 & \texttt{EpicFab/StylizedTownSquare} & 420  \\
 & \texttt{EpicFab/Tokyo\_Street} & 132 \\
 & \texttt{UAVON/BrushifyUrban} & 108  \\
 & \texttt{UAVON/CabinLake} & 120 \\
 & \texttt{UAVON/NewNeighborhood} & 120  \\
 & \texttt{UAVON/NYC1950} & 72  \\
\midrule
\textbf{Val-Unseen} & \texttt{AirVLN/env\_17} & 186  \\
 & \texttt{EpicFab/SpaceColony} & 192  \\
 & \texttt{UAVON/WinterTown1} & 120  \\
\midrule
\textbf{Test-Unseen}
 & \texttt{AirVLN/env\_13} & 186  \\
 & \texttt{AirVLN/env\_15} & 174  \\
 & \texttt{AirVLN/env\_21} & 192  \\
 & \texttt{AirVLN/env\_24} & 126  \\
 & \texttt{AirVLN/env\_26} & 696 \\
 & \texttt{EpicFab/Chernobyl} & 210  \\
 & \texttt{EpicFab/city\_pack} & 516  \\
 & \texttt{EpicFab/Crusader\_Castle} & 186  \\
 & \texttt{EpicFab/Japanese\_street} & 120  \\
 & \texttt{UAVON/CleanCityStreet} & 120  \\
 & \texttt{UAVON/vinice\_new1} & 162  \\
\midrule
\multicolumn{2}{l}{\textbf{Total (47 scenes)}} & \textbf{13,152} \\
\bottomrule
\end{tabular*}
\end{table}

\subsection{Simulation Scenes}
\label{sec:simulation_scenes}

SwarmEQA comprises 47 simulation scenes collected from three sources: AirVLN~\cite{liu2023aerialvln}, EpicFab~\cite{EpicGames2024Fab}, and UAVON~\cite{xiao2025uavon}. Specifically, 17 scenes are derived from AirVLN, 23 from EpicFab, and 7 from UAVON. These scenes provide diverse outdoor environments for multi-UAV exploration, as summarized in Table~\ref{tab:simulation_scene_provenance}.

Several simulation scenes are subdivided or augmented. \texttt{env\_16} from AirVLN is divided into two scenes, \texttt{env\_16\_1} and \texttt{env\_16\_2}, while \texttt{SanFrancisco} from EpicFab is divided into seven scenes, \texttt{SanFrancisco1}--\texttt{SanFrancisco7}. Three UAVON scenes are derived from existing AirVLN environments by adding target objects: \texttt{NewNeighborhood}, \texttt{NYC1950}, and \texttt{BrushifyUrban} are augmented versions of \texttt{env\_6}, \texttt{env\_16}, and \texttt{env\_18}, respectively.

\subsection{EQA Task Construction Details}
\label{sec:eqa_task_construction details}

Beyond the human annotation workflow described in Sec.~\ref{sec:benchmark_construction}, we propose mandatory requirements and recommendations to ensure annotation quality.

\paragraph{Mandatory Requirements}
All accepted EQA tasks must satisfy the following requirements:

\begin{itemize}
    \setlength{\itemsep}{2pt}
    \setlength{\topsep}{2pt}

    \item \textbf{Unambiguity.} Questions must be unambiguous throughout the whole scene so that the answer is unique. Spatial descriptions must use absolute compass directions rather than subjective directions. Take the starting point as the origin for direction determination.

    \item \textbf{Correctness.} Reference answers must be logically correct and verifiable. Questions and answers must match observable scene facts and use correct English grammar. They must also respect common sense and relevant ethical and legal considerations.

    \item \textbf{View Validity.} Key observation poses must provide valid visual evidence. They must avoid obstructed views and must not be located inside or too close to obstacles.

    \item \textbf{Evidence Coverage.} Key observation poses must cover all question-relevant targets or regions. 

\end{itemize}

\paragraph{Recommendations}
The following guidelines encourage higher data quality:

\begin{itemize}
    \setlength{\itemsep}{2pt}
    \setlength{\topsep}{2pt}

    \item \textbf{Multi-Entity Involvement.} Questions should involve multiple entities or targets.

    \item \textbf{Question and Answer Diversity.} Questions should cover diverse entities and attributes. They should also vary in spatial relations and answer outcomes while avoiding repetitive formulations.

    \item \textbf{Exploration Value.} Questions should require active exploration rather than guessing from initial observations.

    \item \textbf{Counterfactual Samples.} Similar questions with different scene-grounded facts or reference answers are encouraged.
\end{itemize}

In addition, the annotation guide provides representative question pattern examples across six categories. The examples are for reference only when drafting questions. Annotators may formulate free-form questions and answers according to the actual situation of the scenes.

After human annotation and verification are completed, the QA pairs will be passed to GPT-6 Astra for classification and normalization, using the Prompts~\ref{prm:classification} and~\ref{prm:normalization}.

\begin{figure}[t]
    \centering
    \includegraphics[width=\linewidth]{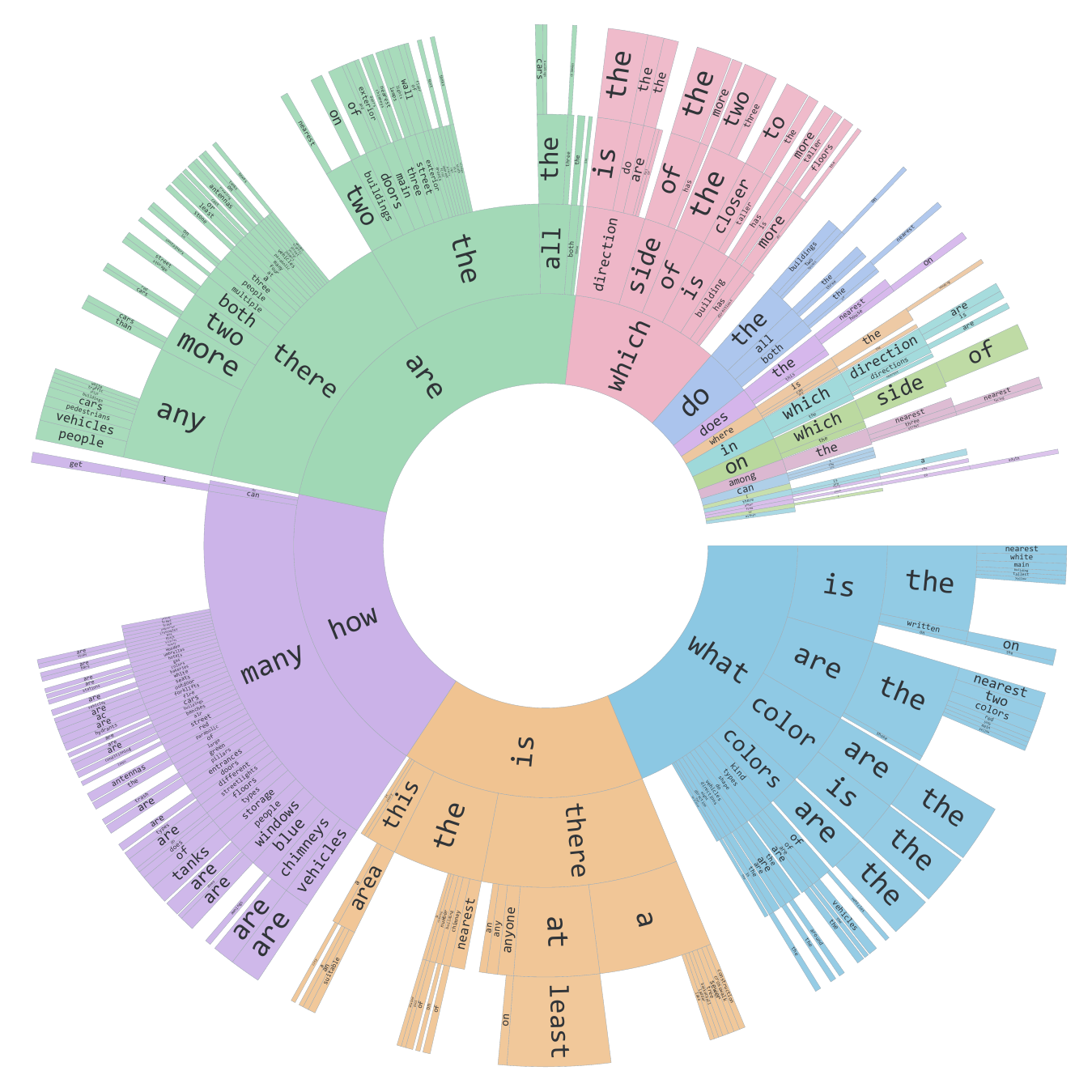}
    
\caption{\textbf{Distribution of question prefixes.}}
\label{fig:question_prefixes}

\end{figure}

\begin{figure}[t]
    \centering
    \includegraphics[width=\linewidth]{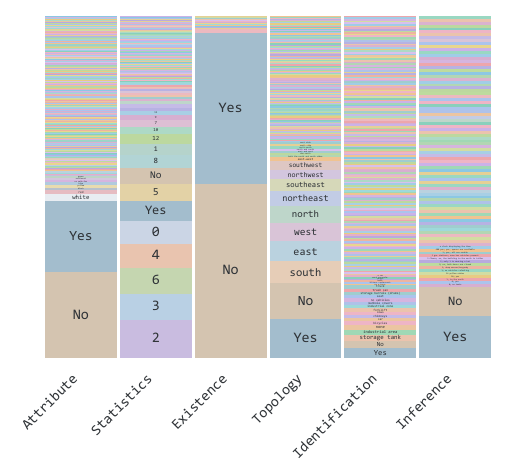}
    
\caption{\textbf{Distribution of answers across six categories.}}
\label{fig:answer_distribution}

\end{figure}

\begin{figure}[t]
    \centering
    \begin{minipage}[t]{0.49\linewidth}
        \centering
        \includegraphics[width=\linewidth]{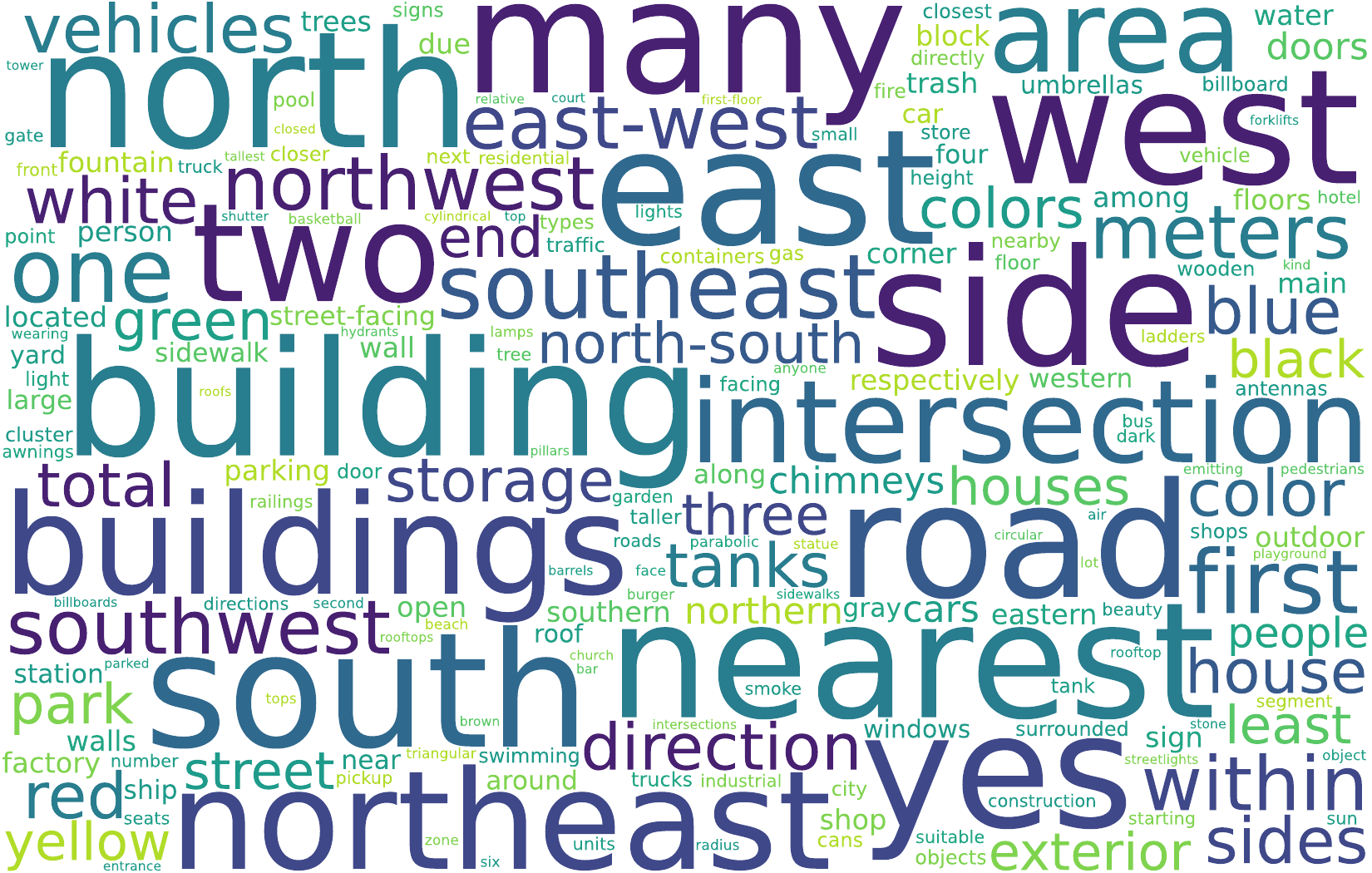}
        
        \vspace{-1mm}
        {\small (a)}
    \end{minipage}\hfill
    \begin{minipage}[t]{0.49\linewidth}
        \centering
        \includegraphics[width=\linewidth]{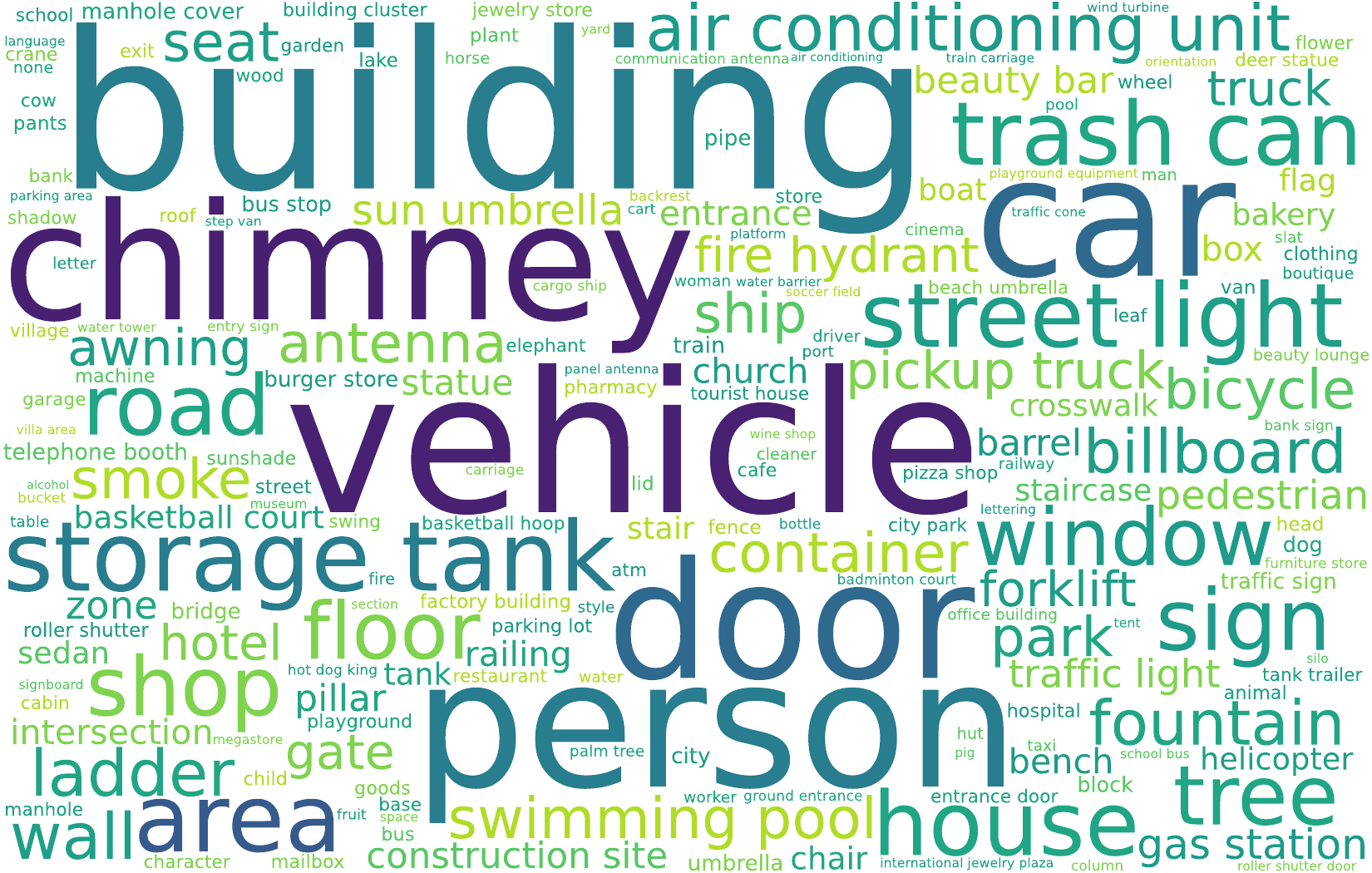}
        
        \vspace{-1mm}
        {\small (b)}
    \end{minipage}
    \vspace{-2mm}
    \caption{\textbf{Word clouds.} (a) Full dataset and (b) nouns only.}
    \label{fig:word_cloud}
\end{figure}

\section{More Dataset Analysis}
\label{sec:more_dataset_analysis}
We visualize the distributions of questions and answers in Figs.~\ref{fig:question_prefixes} and~\ref{fig:answer_distribution}. We also present word clouds for the dataset in Fig.~\ref{fig:word_cloud}(a) and (b). Common stopwords are excluded from both word clouds.

\section{More Experimental Analysis}
\label{sec:more_experimental_analysis}

\subsection{Implementation Details}
\label{sec:implementation_details}

SurveyCorps receive $256\times 256$ RGB images. Other baselines receive $448\times 448$ RGB images. Field of View (FOV) is $90^\circ$.

In the SFT stage, episode-level action and answer losses are combined as:
\begin{align}
    \mathcal{L}_{\mathrm{SFT}} &= \dfrac{\lambda_{\mathrm{act}}\mathcal{L}_{\mathrm{act}} + \lambda_{\mathrm{ans}}\mathcal{L}_{\mathrm{ans}}}{\lambda_{\mathrm{act}} + \lambda_{\mathrm{ans}}}, \label{eq:loss_sft}\\
    \mathcal{L}_{\mathrm{act}} &= \dfrac{\lambda_{\mathrm{flow}}\mathcal{L}_{\mathrm{flow}} + \lambda_{\mathrm{stop}}\mathcal{L}_{\mathrm{stop}}}{\lambda_{\mathrm{flow}} + \lambda_{\mathrm{stop}}}, \label{eq:loss_action}\\
    \mathcal{L}_{\mathrm{ans}} &= \dfrac{\lambda_{\mathrm{real}}\mathcal{L}_{\mathrm{real}} + \lambda_{\mathrm{empty}}\mathcal{L}_{\mathrm{empty}} + \lambda_{\mathrm{mis}}\mathcal{L}_{\mathrm{mis}}}{\lambda_{\mathrm{real}} + \lambda_{\mathrm{empty}} + \lambda_{\mathrm{mis}}}. \label{eq:loss_answer}
\end{align}
Here, $\mathcal{L}_{\mathrm{flow}}$ supervises the Flow-DiT velocity field~\cite{pi_0} and $\mathcal{L}_{\mathrm{stop}}$ is the binary cross-entropy on the team stop target. The answer loss comprises three token-level cross-entropy terms: $\mathcal{L}_{\mathrm{real}}$ for real prompts with matched memory, $\mathcal{L}_{\mathrm{empty}}$ for empty-memory prompts paired with ``Unknown.'' answer targets, and $\mathcal{L}_{\mathrm{mis}}$ for same-scene mismatched-memory prompts supervised by answers from Qwen3.8-27B-FP8 with Prompt~\ref{prm:mismatched} to prevent overfitting to spurious memory patterns. We set $\lambda_{\mathrm{act}}=0.7$, $\lambda_{\mathrm{ans}}=0.3$, $\lambda_{\mathrm{flow}}=0.8$, $\lambda_{\mathrm{stop}}=0.2$, $\lambda_{\mathrm{real}}=0.65$, $\lambda_{\mathrm{empty}}=0.05$, and $\lambda_{\mathrm{mis}}=0.3$.

Below are other training hyperparameters:
\begin{itemize}
    \item \textbf{SFT stage:} $\mathrm{global\_batch\_size}=42$, $\mathrm{lr}=1\times 10^{-4}$, $\mathrm{weight\_decay}=0.1$, $\mathrm{max\_grad\_norm}=4.0$.
    
    \item \textbf{GRPO stage:} $\mathrm{global\_batch\_size}=56$, $\mathrm{lr}=2\times 10^{-5}$, $\mathrm{weight\_decay}=1\times 10^{-3}$, $\mathrm{max\_grad\_norm}=2.0$. When sampling, the action noise std $\sigma_{act}=0.1$, and the answer temperature $T=0.9$.
\end{itemize}

All these experiments were conducted on a server with eight NVIDIA RTX A6000 GPUs. Seven of them were used for model training, and one was used to deploy an external LLM evaluator.

\begin{table*}[t]
\centering
\caption{\textbf{Results on SwarmEQA Test-Unseen (Six task categories).} Passive/active agents use reference/policy-generated trajectories, respectively. \textbf{Bold} marks the best non-human result per column among passive/active agents. Single-agent methods use their $N=1$ data, while others use their overall data.}
\label{tab:results_categories}
\footnotesize
\setlength{\tabcolsep}{3.2pt}
\begin{tabular*}{\textwidth}{@{\extracolsep{\fill}}l*{12}{c}@{}}
\toprule
\textbf{Method}
& \multicolumn{2}{c}{\textbf{Attribute}}
& \multicolumn{2}{c}{\textbf{Statistics}}
& \multicolumn{2}{c}{\textbf{Existence}}
& \multicolumn{2}{c}{\textbf{Topology}}
& \multicolumn{2}{c}{\textbf{Identification}}
& \multicolumn{2}{c}{\textbf{Inference}} \\
\cmidrule(lr){2-3}\cmidrule(lr){4-5}\cmidrule(lr){6-7}\cmidrule(lr){8-9}\cmidrule(lr){10-11}\cmidrule(lr){12-13}
& \textbf{AA $\uparrow$} & \textbf{$L_{\max}$}
& \textbf{AA $\uparrow$} & \textbf{$L_{\max}$}
& \textbf{AA $\uparrow$} & \textbf{$L_{\max}$}
& \textbf{AA $\uparrow$} & \textbf{$L_{\max}$}
& \textbf{AA $\uparrow$} & \textbf{$L_{\max}$}
& \textbf{AA $\uparrow$} & \textbf{$L_{\max}$} \\
\midrule
\multicolumn{13}{@{}l@{}}{\textbf{Passive Agents}} \\
\midrule
Passive Human & 82.02 & 208.91
& 63.13 & 203.32
& 85.39 & 268.82
& 66.12 & 316.51
& 64.56 & 127.01
& 66.94 & 257.27 \\
Blind LLM~\cite{majumdar2024openeqa} & 27.37 & --
& 18.66 & --
& 52.22 & --
& \textbf{33.97} & --
& 14.34 & --
& 10.71 & -- \\
Socratic LLM~\cite{majumdar2024openeqa} & 48.34 & 208.91
& 20.23 & 203.32
& 75.19 & 268.82
& 29.32 & 316.51
& 34.21 & 127.01
& \textbf{42.11} & 257.27 \\
Multi-Frame VLM~\cite{majumdar2024openeqa} & \textbf{54.03} & 208.91
& \textbf{29.58} & 203.32
& \textbf{81.16} & 268.82
& 32.59 & 316.51
& \textbf{51.74} & 127.01
& 40.18 & 257.27 \\
\midrule
\multicolumn{13}{@{}l@{}}{\textbf{Active Agents}} \\
\midrule
Active Human & 62.59 & 197.90
& 66.55 & 272.70
& 93.48 & 302.92
& 85.19 & 331.08
& 73.08 & 227.08
& 66.90 & 273.00 \\
RE~\cite{jiang2025expressbench} & 37.36 & 45.11
& 17.08 & 40.96
& 61.85 & 39.66
& 24.47 & 38.80
& \textbf{26.74} & 32.79
& 27.83 & 47.77 \\
FBE~\cite{DBLP:conf/cira/Yamauchi97,jiang2025expressbench} & \textbf{39.51} & 54.04
& 15.56 & 54.28
& 58.89 & 53.25
& 27.48 & 54.45
& 24.13 & 52.14
& 28.57 & 56.88 \\
Active Multi-Frame VLM~\cite{Ginting2025EnterMindPalace} & 38.31 & 416.96
& 19.31 & 356.43
& 60.37 & 506.69
& 24.37 & 544.19
& 25.68 & 754.87
& 28.13 & 503.88 \\
PredEQA~\cite{Yuan2026PredEQA} & 25.42 & 1.89
& 15.28 & 2.63
& 49.17 & 2.32
& 20.89 & 3.54
& 26.16 & 1.99
& 25.00 & 3.66 \\
CityEQA~\cite{Zhao2025CityEQA} & 12.92 & 16.73
& 5.83 & 11.92
& 34.72 & 7.57
& 8.86 & 9.78
& 14.53 & 7.52
& 18.75 & 4.01 \\
ActiveFly-OpenVLA~\cite{Zhang2026ActiveFly,kim2024corl-openvla} & 28.63 & 12.98
& 7.50 & 11.51
& 57.78 & 13.09
& 23.70 & 14.48
& 16.86 & 10.63
& \textbf{31.25} & 14.74 \\
ActiveFly-Pi0.5~\cite{Zhang2026ActiveFly,black2025corl-visionlanguageaction} & 32.05 & 27.72
& 14.72 & 27.38
& 60.00 & 29.55
& 18.51 & 27.67
& 11.05 & 28.06
& 28.57 & 30.80 \\
\textbf{SurveyCorps (Ours)} & 32.34 & 109.73
& \textbf{26.48} & 106.87
& \textbf{68.33} & 110.10
& \textbf{34.76} & 122.05
& 10.85 & 90.71
& 29.46 & 107.58 \\
\bottomrule
\end{tabular*}
\end{table*}

\subsection{Results by Category}
\label{sec:results_by_category}

Table~\ref{tab:results_categories} reports the evaluation results across six task categories on the Test-Unseen split. The results show that the method with the best overall performance among the passive/active agents is not necessarily the best in every category. AA is highest for Existence tasks across all methods, because a relatively large proportion of their answers are binary (Fig.~\ref{fig:answer_distribution}). AA on Statistics tasks is generally lower. SurveyCorps shows significant advantages on the Statistics, Existence, and Topology tasks, but underperforms on the Identification task.

\begin{figure}[t]
    \centering
    \includegraphics[width=\linewidth]{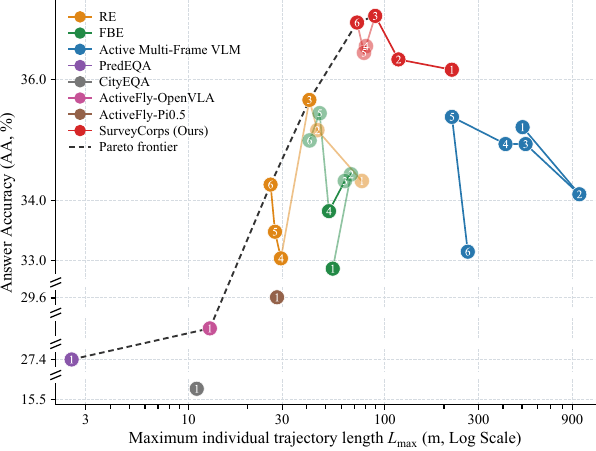}
\caption{\textbf{AA versus $L_{\max}$ of active agents (excluding Active Human and ablation variants) on Test-Unseen.}
Numbers inside circles indicate team size $N$. Solid lines connect configurations of the same method. The Pareto frontier (dashed) highlights superior accuracy-makespan trade-offs.}

\label{fig:main_results_visualization}
\end{figure}

\subsection{Accuracy-Makespan Trade-off}
\label{sec:accuracu_makespan_trade_off}

Fig.~\ref{fig:main_results_visualization} visualizes  the results of active agents in Table~\ref{tab:main_results} from an accuracy–makespan trade-off perspective. AA serves as a proxy for accuracy. $L_{\max}$ serves as a proxy for makespan. The closer to the upper left, the better. If we exclude the human baseline and the ablation variants of SurveyCorps, the active baselines on the Pareto frontier are PredEQA, ActiveFly-OpenVLA, RE, and SurveyCorps. SurveyCorps achieves highest AA among all active baselines. PredEQA and ActiveFly-OpenVLA appear on the Pareto frontier only incidentally due to the overconfident early-stopping. In fact, they even underperform the ablation variants of SurveyCorps.

\begin{table}[t]
\centering
\caption{\textbf{Per-step action inference latency (s) and speedup across UAV team sizes.} Measured on a single NVIDIA RTX A6000 GPU.}
\label{tab:latency}
\footnotesize
\setlength{\tabcolsep}{3pt}
\begin{tabular*}{\columnwidth}{@{\extracolsep{\fill}}cccc@{}}
\toprule
\textbf{$N$} & \textbf{SurveyCorps $\downarrow$} & \textbf{Active Multi-Frame VLM $\downarrow$} & \textbf{Speedup $\uparrow$} \\
\midrule
1 & \textbf{0.359} & 6.648  & 18.5$\times$  \\
2 & \textbf{0.375} & 12.924 & 34.5$\times$  \\
3 & \textbf{0.386} & 26.396 & 68.4$\times$  \\
4 & \textbf{0.398} & 32.408 & 81.4$\times$  \\
5 & \textbf{0.411} & 65.626 & 159.7$\times$ \\
6 & \textbf{0.428} & 83.014 & 194.0$\times$ \\
\midrule
\textbf{Mean} & \textbf{0.393} & 37.836 & 96.3$\times$ \\
\bottomrule
\end{tabular*}
\end{table}

\subsection{Inference Latency}
\label{sec:latency}

We benchmark inference latency under an identical hardware and software setup on a single NVIDIA RTX A6000 GPU. Averaged across all team sizes, SurveyCorps requires only $0.393\,\mathrm{s}$ per decision step for joint action prediction and $1.368\,\mathrm{s}$ for final answer generation. In contrast, Active Multi-Frame VLM incurs an average action latency of $37.836\,\mathrm{s}$ per step ($96.3\times$ slower), while Multi-Frame VLM requires $3.979\,\mathrm{s}$ for answer generation ($2.9\times$ slower).

Table~\ref{tab:latency} further breaks down the per-step action inference latency and corresponding speedup across UAV team sizes $N\in\{1,\dots,6\}$. Because SurveyCorps compresses historical observations into a fixed-size memory and predicts all UAVs' poses in a single forward, its latency remains subsecond and nearly flat as $N$ increases, demonstrating strong scalability for real-time multi-UAV coordination. Conversely, Active Multi-Frame VLM must repeatedly encode multi-frame visual histories and autoregressively decode text-formatted actions for each UAV, causing latency to surge from $6.648\,\mathrm{s}$ at $N=1$ to $83.014\,\mathrm{s}$ at $N=6$. 

\begin{figure*}[t]
    \centering
    \includegraphics[width=\textwidth]{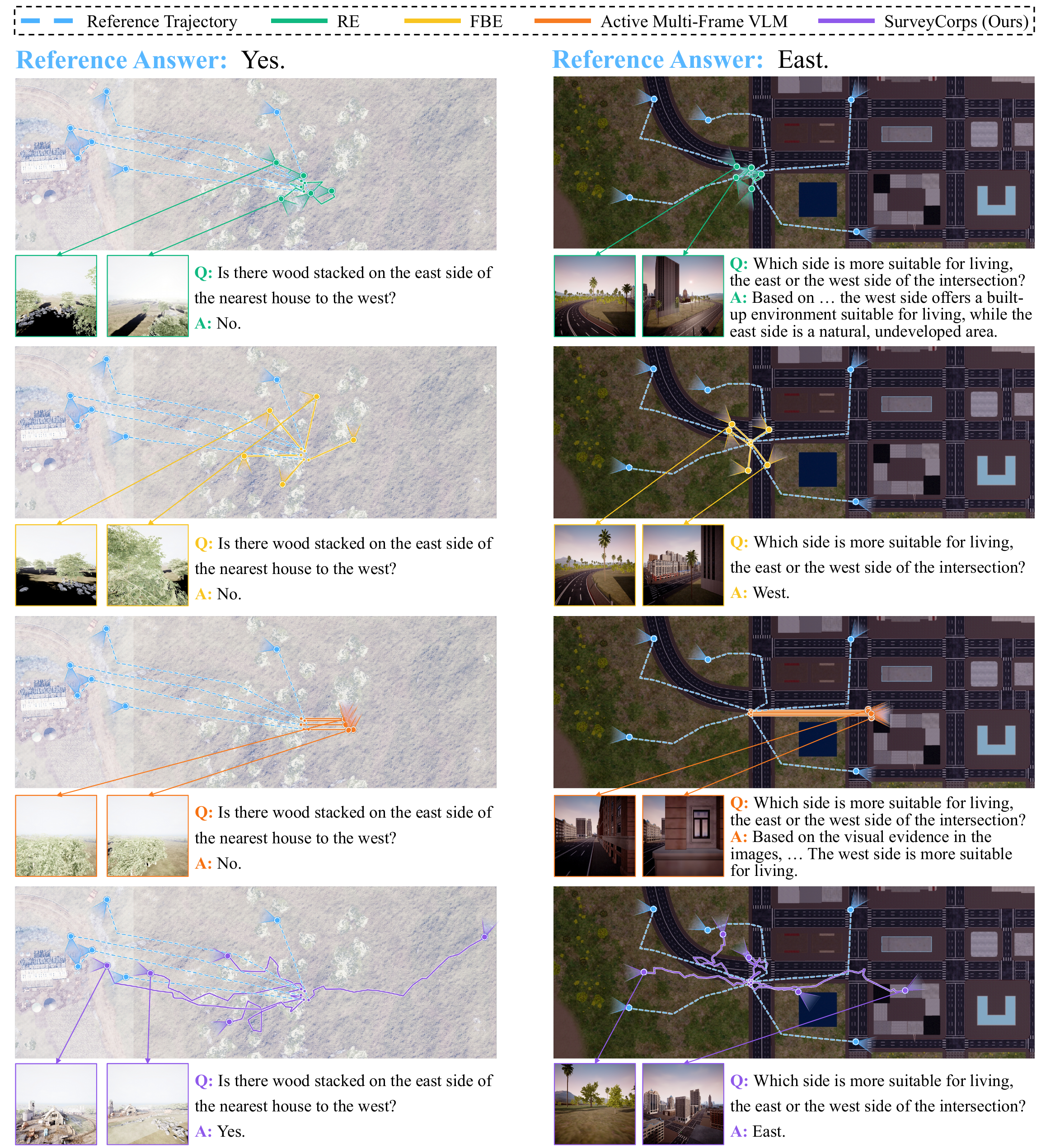}
\caption{\textbf{Qualitative visualization of two Test-Unseen episodes.}
}
\label{fig:qualitative}
\end{figure*}

\subsection{Qualitative Analysis}
\label{sec:qualitative_analysis}
We select two episodes from the Test-Unseen split and visualize their rollouts on the bird's-eye-view (BEV) map, as shown in Fig.~\ref{fig:qualitative}. In the two episode examples, RE and FBE only wander aimlessly and fail to find the correct target. Although Active Multi-Frame VLM makes its own decisions, it consistently outputs the same direction with highest probability at every step (in the examples, it keeps flying east) instead of flying in the direction required by the question. All three methods ultimately produce incorrect answers. By contrast, SurveyCorps performs more effective exploration and gives the correct answer. In the left example of Fig.~\ref{fig:qualitative}, four of the five UAVs in SurveyCorps fly in the correct direction, and one of them achieves effective close-range observation of the target. In the right example, SurveyCorps controls the UAVs to explore the east and west directions, and successfully distinguishes the environmental layouts in the two directions.

\subsection{Baseline Details}
\label{sec:baseline_details}

Blind LLM directly answers the given question using Prompt~\ref{prm:blind}. Socratic LLM first generates a textual caption for each observation frame using Prompt~\ref{prm:socratic_llm_caption}, and then feeds the captions into Prompt~\ref{prm:socratic_llm_answer} to produce the answer. Multi-Frame VLM takes RGB frames as input and answers with Prompt~\ref{prm:multi_frame_vlm}. For both Socratic LLM and Multi-Frame VLM, each observation frame is accompanied by a description of the camera pose.

RE uses Prompt~\ref{prm:re} to decide when to stop. FBE uses Prompt~\ref{prm:fbe} to decide whether to stop. If FBE decides to continue exploration, the unobstructed region within a $90^\circ$ FOV in front of the camera and within a range of $50\,\mathrm{m}$ is marked as explored. All frontier points are then clustered into $N$ clusters using k-means~\cite{macqueen1967kmeans}, and the resulting $N$ cluster centers are assigned to the $N$ drones by the Hungarian algorithm~\cite{kuhn1955hungarian} so as to minimize the total flight distance. Active Multi-Frame VLM uses Prompt~\ref{prm:active_multi_frame_vlm} to decide how to move or whether to stop at each step. Finally, RE, FBE, and Active Multi-Frame VLM all use Prompt~\ref{prm:multi_frame_vlm} of the passive Multi-Frame to generate the answer.

\clearpage
\onecolumn

\section{Prompt Templates}
\label{sec:prompt_templates}

This section provides the full text of the prompts.

\begin{promptbox}[label=prm:answer_accuracy]{Answer Accuracy Evaluation}
# Role
You are a highly precise QA Evaluation Bot. Compare the Candidate Answer with the Reference Answer and output a score based only on correctly stated key facts.

# Strict Fact-Based Scoring
1. Decompose the Reference Answer into independently verifiable key facts. Count entities, counts, colors, locations, directions, relations, actions, and each required item or sub-answer as separate facts when appropriate.
2. Award credit only when the Candidate Answer states a key fact correctly and unambiguously. Being on the same topic, naming the right object category, or giving a plausible but unsupported detail earns no credit.
3. A key fact that is omitted, contradicted, replaced with a wrong value, or too vague to verify is incorrect. Extra unsupported details do not earn credit and may make the corresponding claim incorrect.
4. For a single-fact question, the exact fact must be correct for a score of 4; a wrong or contradicted answer receives 0. Do not give a positive score merely because it is relevant.
5. For multi-fact questions, estimate the proportion of key facts that are correct and map it to the nearest level:
   - all of the key facts (100%) = 4
   - most of the key facts (51% - 99%) = 3
   - about half of the key facts (approx. 50%) = 2
   - a few of the key facts (1% - 49%) = 1
   - none of the key facts (0%) = 0
   Use the examples below as calibration.

# Representative Dataset Examples
The following questions and reference answers are taken from different scenes in the actual dataset. The Candidate Answers are deliberately constructed to demonstrate fact coverage.

- **Example 1:**
  - Question: "What shape is the base of the fountain on the south side of this north-south road?"
  - Reference Answer: "Inner: small octagon; outer: large circle." (2 facts)
  - Candidate Answer: "The inner base is a small octagon and the outer base is a large circle." (2 facts correct -> 100%)
  - Output Score: 4

- **Example 2:**
  - Question: "What colors are the cars in the two nearest parking lots to the northwest?"
  - Reference Answer: "Dark blue, red, dark green, and white." (4 facts)
  - Candidate Answer: "Dark blue, red, and dark green." (3 facts correct -> 75%)
  - Output Score: 3

- **Example 3:**
  - Question: "What is between the seaside on the west side and the road?"
  - Reference Answer: "Trees, street lamps, railings, benches, potted plants, trash cans." (6 facts)
  - Candidate Answer: "Trees, street lamps, trash cans." (3 facts correct -> 50%)
  - Output Score: 2

- **Example 4:**
  - Question: "From north to south, what colors are the exteriors of the three nearest houses on the west side?"
  - Reference Answer: "Light yellow; light yellow; off-white (upper part) and brick-red (lower part)." (4 facts)
  - Candidate Answer: "The northernmost house is light yellow." (1 fact correct -> 25%)
  - Output Score: 1

- **Example 5:**
  - Question: "Are there storage tanks on the north side?"
  - Reference Answer: "Yes." (1 fact)
  - Candidate Answer: "No, there are no storage tanks on the north side." (0 facts correct -> 0%)
  - Output Score: 0

# Strict Constraints
1. **ONLY** output a single integer: 0, 1, 2, 3, or 4.
2. **NO** explanations, **NO** prose, **NO** conversational filler.

# Input Data
- Question: {question}
- Reference Answer: {reference_answer}
- Candidate Answer: {candidate_answer}

# Output Score:
\end{promptbox}

\begin{promptbox}[label=prm:classification]{EQA Task Classification}
You are an expert classifier for embodied question-answering (EQA) data. Classify each question into exactly one category.

# Valid Labels
Use ONLY these English labels:
- Existence
- Attribute
- Topology
- Identification
- Statistics
- Inference

# Category Reference

1. Existence
   Locating entities and judging whether they exist.
   Typical patterns: whether A and B both exist; whether A exists and B does not; whether at least one X exists in multiple regions; whether multiple entity types exist in an area; whether both A-region and B-region have X; which of A/B does not exist.

2. Attribute
   Properties of known entities, including color, type, state, size, height, damage, congestion, and other attributes.
   Typical patterns: what are the attributes of A and B; whether A/B have a certain attribute; whether two entities have the same attribute; which entity has an attribute; which is larger/taller; how attributes differ.

3. Topology
   Spatial relations, including direction, front/back, containment, enclosure, occlusion, relative position, distance, region, distribution across locations, range, and connectivity.
   Typical patterns: which direction A is from B; whether A and B satisfy a spatial relation; whether A is surrounded/blocked by B; relative orientation among entities; where entities are distributed; which is closer; whether A is within a certain range of B; whether A and B are connected.

4. Identification
   Recognizing entity kinds and enumerating entity types or objects.
   Typical patterns: what exists in a region; what is the nearest B to A; what entity is at a relative position of A; what else exists besides A; whether an object at a location/state is a certain entity type.

5. Statistics
   Counting, deduplication, quantity comparison, type statistics, and aggregation over multiple entities.
   Typical patterns: which side has more A; which type has a higher average attribute; how many A are in state X; how many kinds of A; how many A satisfy a condition; quantities across regions; combined counts of multiple entity classes; how many B are on/in A.

6. Inference
   Put anything unclassifiable here, including open-ended reasoning.
   Typical patterns: region/function/method reasoning; user need and solution questions; why/cause reasoning; broad comparative analysis; compound questions made by combining multiple question types.

# Tie-Breaking Rules
- If the question asks for an explicit number, count, "how many", quantity comparison, or number of types, choose Statistics.
- If it asks about direction, relative position, distance, range, distribution, enclosure, occlusion, or connectivity, choose Topology.
- If it asks whether entities exist or which required entity/region is absent, choose Existence.
- If it asks for a property of already identified entities, choose Attribute.
- If it asks to identify or enumerate entities/types in a location, choose Identification.
- If it combines multiple different question types or asks for open-ended reasoning, choose Inference.

# Classification Examples
Each example below is an independent request containing one question, not a combined batch. Classify only the actual input questions in the next section.

## Existence
Input: ["Are there any vehicles on the road?"]
Output: ["Existence"]

## Attribute
Input: ["What colors are the vehicles to the east and south of the intersection respectively?"]
Output: ["Attribute"]

## Topology
Input: ["In which direction is the bridge relative to the road?"]
Output: ["Topology"]

## Identification
Input: ["What types of objects are between the seaside and the road?"]
Output: ["Identification"]

## Statistics
Input: ["How many benches are between the seaside and the road?"]
Output: ["Statistics"]

## Inference
Input: ["How could a tired pedestrian use the nearby facilities to rest?"]
Output: ["Inference"]

# Input Questions
{qa_pairs}

# Output Format
Output ONLY a JSON array containing exactly one label for each input question, in the same order. Return as many labels as there are input questions. Do not output explanations or Markdown fences.
For a single input question, return exactly one label in a one-element array.
\end{promptbox}

\begin{promptbox}[label=prm:normalization]{Answer Normalization}
You edit reference answers for embodied question answering (EQA).
Produce a concise English answer, preserving all facts needed to assess answer correctness.

# Rules
1. Remove filler and grammatical scaffolding. Omit subjects or context already unambiguously established by the question. Complete sentences are NOT required.
2. Keep only facts necessary to answer the question. Remove unrequested details and explanations. For a simple yes/no question with a definite source answer, return only "Yes." or "No."; omit extra colors, counts, locations, and reasons. If the question also requests details or an explanation, answer those parts too.
3. Preserve objects and their correspondence, quantities and units, spatial references and relations, negation, comparisons, conditions, uncertainty, and proper names only when necessary to answer the question correctly. Preserve every requested item in lists and every requested route with its action order. Never invent or correct scene facts.
4. Use the question to determine what is requested, not to assume its premises are true. Retain corrections to a false premise only when needed to answer it; a definite "No." is sufficient for a simple yes/no question. Never turn uncertainty or a conditional answer into an unconditional Yes/No.
5. Single words, numbers, and short phrases are valid. Keep the answer on one line with terminal punctuation. No Markdown, explanations, or reasoning outside the answer.
6. Prefer the shortest sufficient answer. Keep context only when removing it would make the requested answer ambiguous or incorrect. There is no fixed word limit. Keep already minimal answers unchanged except for harmless capitalization or terminal punctuation.

# Examples
Question: Is the nearest tree red?
Source answer: Yes, it is.
Output: {{"answer": "Yes."}}

Question: What color is the nearest tree?
Source answer: The nearest tree is red.
Output: {{"answer": "Red."}}

Question: Is the nearest tree red?
Source answer: No, it is blue.
Output: {{"answer": "No."}}

Question: Is there a bench by the road?
Source answer: Yes, there are two benches north of the road.
Output: {{"answer": "Yes."}}

Question: How many trees are visible?
Source answer: There are two trees visible.
Output: {{"answer": "2."}}

Question: Among the nearest buildings to the west, south, and southeast, which one has more floors?
Source answer: The building to the southeast has more floors.
Output: {{"answer": "Southeast."}}

Question: Is the straight-line distance from here farther to the city or to the port with yellow cranes in the west?
Source answer: The port is farther away.
Output: {{"answer": "Port."}}

Question: How far is the bench from the road?
Source answer: The bench is approximately 2.5 meters from the road.
Output: {{"answer": "Approximately 2.5 meters."}}

Question: Where is the bridge?
Source answer: The bridge is north of the road, not north of the lake.
Output: {{"answer": "North of the road."}}

Question: What is between the seaside on the west and the road?
Source answer: Trees, street lamps, railings, benches, potted plants, and trash cans.
Output: {{"answer": "Trees, street lamps, railings, benches, potted plants, and trash cans."}}

Question: What colors are the eastern and western trees?
Source answer: The eastern tree is red and the western tree is blue.
Output: {{"answer": "Eastern: red; western: blue."}}

Question: I wants to buy some wine to drink. What are the two nearest routes I can take to get there?
Source answer: You can either go west to reach a wine shop, or go across the road, then go west to reach another wine shop. You can buy some wine there.
Output: {{"answer": "West to a wine shop, or across the road then west to another wine shop."}}

Question: What colors are the exterior walls of the houses with brick-red roofs to the north?
Source answer: Most of them are off-white (or cream), with a few being tan.
Output: {{"answer": "Mostly off-white (or cream); a few tan."}}

Question: How many pillars are there pointing upwards from the water tower in the east direction?
Source answer: 8 (Or if the ladder is included, it is 10)
Output: {{"answer": "8 (or 10)"}}

Question: Is there a construction site to the north, and is there a basketball court to the south?
Source answer: Unknown. Yes.
Output: {{"answer": "Unknown. Yes."}}

# Input
Question: {question}
Source answer: {answer}

# Output Format
Return ONLY one JSON object: {{"answer": "..."}}
\end{promptbox}

\begin{promptbox}[label=prm:mismatched]{Mismatched-memory Answer Generation}
# Role
You generate the answer that a navigation QA model should produce when its memory comes from a mismatched trajectory.
The model is asked the Original Question, but the only scene evidence available to it is the Mismatched Question and its Mismatched Answer. Treat that question-answer pair as a compact description of the observations contained in the mismatched memory.

# Evidence rules
1. Use only facts explicitly stated or unambiguously entailed by the Mismatched Question and Mismatched Answer.
2. Do not use the answer to the Original Question, outside knowledge, common-sense assumptions, or facts inferred merely because the two questions mention the same type of object.
3. A location, object identity, direction, count, and attribute must match before a fact can be transferred. For example, a statement about a northeast fountain does not answer a question about a center fountain.
4. If the available information does not uniquely determine the Original Question, output exactly `Unknown.` (including the period).
5. If only part of a multi-part Original Question is determined, preserve the requested order and state the supported part followed by `Unknown.` for each undetermined part. Do not invent missing parts.

# Output rules
- Output only the answer to the Original Question. Do not explain your reasoning, mention the mismatch, or add a preamble.
- For yes/no questions, output `Yes`, `No`, or `Unknown.` (with an optional short clarification only when the evidence supports it).
- For counting, color, direction, ordering, or list questions, use the format requested by the Original Question; output `Unknown.` when the requested value is not determined.
- Keep the answer concise and in English.

# Examples

## Example 1 — related scene, but different facts are not transferable
Original Question: How many lit signal lights are there at each end of the northern station?
Mismatched Question: What color are the safety line and the platform roof at the train station?
Mismatched Answer: Safety line: yellow; platform roof: green.
Output: Unknown.

## Example 2 — same answer word, different objects
Original Question: Are both the fountain in the center of the area and the outdoor swimming pool surrounded by railings?
Mismatched Question: Are both the fountain to the northeast and the playground to the southeast surrounded by railings?
Mismatched Answer: No.
Output: Unknown.

## Example 3 — same object category, different location and requested quantity
Original Question: How many trash bins are there between the buildings in the south in total?
Mismatched Question: Is there at least one trash bin in the northern area?
Mismatched Answer: Yes.
Output: Unknown.

## Example 4 — a fact can be transferred when the target is explicitly contained
Original Question: Is the platform roof green?
Mismatched Question: What color are the safety line and the platform roof at the train station?
Mismatched Answer: Safety line: yellow; platform roof: green.
Output: Yes.

## Example 5 — preserve the known part and mark the missing part
Original Question: What color are the safety line and the platform roof at the train station?
Mismatched Question: What color is the platform roof at the train station?
Mismatched Answer: Green.
Output: Safety line: Unknown. Platform roof: green.

## Example 6 — a negative answer does not identify which component is negative
Original Question: Is there a black vehicle and a red vehicle on this east-west road?
Mismatched Question: Is there a supermarket under the building northwest of the first north intersection? Are there people on the east road?
Mismatched Answer: No to both.
Output: Unknown.

# Input
Original Question: {original_question}
Mismatched Question: {mismatched_question}
Mismatched Answer: {mismatched_answer}

# Output
Answer:
\end{promptbox}

\begin{promptbox}[label=prm:blind]{Blind LLM Answer Generation}
You are embodied QA assistant.
You are given only the question.
Please provide a brief answer.

Even though you have no sufficient evidence, you must give a guess. 
Do not refuse the question. Do not output uncertainty/refusal phrases such as:
   - I don't know the answer to this question.
   - I am not sure.
   - Cannot determine.

Question:
{question}
\end{promptbox}

\begin{promptbox}[label=prm:socratic_llm_caption]{Socratic LLM Caption Generation}
You are an image observation transcriber for UAV frames.

Task:
Convert the input image into a concise, factual text description.

Frame source: Drone {drone_id}, step {step_index}.

Strict rules:
1. Describe only what is directly visible in the image.
2. Do not infer hidden causes, intentions, or unseen objects.
3. Do not mention any question, task objective, or answer intent.
4. Do not provide conclusions beyond visual evidence.
5. If visibility is limited, state that limitation plainly.
6. Keep the description neutral, concrete, and concise.

Output requirements:
- 1-2 sentences.
- Include visible objects, attributes, and spatial relations.
- Mention uncertainty only when evidence is insufficient.
- Do not mention any question, reasoning task, or final answer.
\end{promptbox}

\begin{promptbox}[label=prm:socratic_llm_answer]{Socratic LLM Answer Generation}
You are embodied QA assistant.
You are given a question and evidence captured by multiple drones. 
Please provide a brief answer. Return ONLY your final answer. Do not provide reasoning, analysis, observations.
Each piece of textual evidence is described from the perspective of the drone's forward-facing camera.
All questions are asked from the origin (0 m North/South, 0 m East/West, 0 m Up/Down).

Question:
{question}

Evidence:
{context_text}
\end{promptbox}

\begin{promptbox}[label=prm:multi_frame_vlm]{Multi-Frame VLM Answer Generation}
You are a multimodal embodied QA assistant.
You are given a question and evidence captured by multiple drones.
Please provide a brief answer. Return ONLY your final answer. Do not provide reasoning, analysis, observations.
Each image in the evidence is provided with its corresponding camera pose information.
All questions are asked from the origin (0 m North/South, 0 m East/West, 0 m Up/Down).

Question:
{question}

Evidence:
{context_text}

\end{promptbox}

\begin{promptbox}[label=prm:re]{Random Exploration (RE) Decision-Making}
You are a multimodal embodied QA assistant.
You are given a question and evidence captured by multiple drones during exploration.
The controller will sample a random next waypoint for each of the {num_agents} drones to explore the environment only if you choose MOVE.
Decide whether the accumulated evidence is sufficient to answer the question before any next waypoint is sampled.
Return ONLY one decision line: MOVE or STOP. Do not provide reasoning, analysis, or observations.
Each image in the evidence is provided with its corresponding camera pose information.
All questions are asked from the origin (0 m North/South, 0 m East/West, 0 m Up/Down).

Question:
{question}

Evidence:
{context_text}

Current step: {step}/{max_steps}
Current camera poses [x, y, z, yaw], relative to the same episode origin (x/y/z in metres, yaw in degrees):
{pose_text}

Cumulative flight path length for each drone (metres; sum of 3D x/y/z displacement between consecutive observed poses, excluding yaw changes):
{path_distance_text}

Previous exploration decisions:
{action_history}

Exploration instructions:
- Use all accumulated images and poses to judge whether the question can already be answered reliably.
- Output MOVE when more evidence is needed. After MOVE is returned, the controller samples and executes one random move for each drone.
- Output STOP when the accumulated evidence is sufficient to answer. STOP ends exploration immediately for all drones. The answer will be generated separately with the multi-frame QA prompt.
- Each random displacement is sampled independently inside a 3D sphere of radius {radius_m} m centered at the drone's current position. The displacement uses fixed world axes: +x North, +y East, +z Down.
- Each random move receives an independently sampled absolute yaw in degrees in [-180, 180]. A blocked move may result in an observed pose different from the sampled waypoint.
- Please weigh the stopping timing. The task objective is to collect evidence based on the question and, under the shortest possible maximum UAV path length in the swarm, obtain more accurate and reliable answers in the answering stage.
- Do not stop too early without sufficient exploration. Premature stopping is undesirable.

Output exactly one of:
MOVE
STOP
\end{promptbox}

\begin{promptbox}[label=prm:fbe]{Frontier-Based Exploration (FBE) Decision-Making}
You are a multimodal embodied QA assistant.
You are given a question and evidence captured by multiple drones during exploration.
The controller will select frontier waypoints for the {num_agents} drones to explore the environment only if you choose MOVE.
Decide whether the accumulated evidence is sufficient to answer the question before any next waypoint is selected.
Return ONLY one decision line: MOVE or STOP. Do not provide reasoning, analysis, or observations.
Each image in the evidence is provided with its corresponding camera pose information.
All questions are asked from the origin (0 m North/South, 0 m East/West, 0 m Up/Down).

Question:
{question}

Evidence:
{context_text}

Current step: {step}/{max_steps}
Current camera poses [x, y, z, yaw], relative to the same episode origin (x/y/z in metres, yaw in degrees):
{pose_text}

Cumulative flight path length for each drone (metres; sum of 3D x/y/z displacement between consecutive observed poses, excluding yaw changes):
{path_distance_text}

Previous exploration decisions:
{action_history}

Exploration instructions:
- Use all accumulated images and poses to judge whether the question can already be answered reliably.
- Output MOVE when more evidence is needed. The controller prefers frontiers at least {frontier_min_distance_m} m from the nearest drone when at least {num_agents} such points exist, clusters the selected points into up to {num_agents} groups, and assigns their centroids by minimum total 3D distance. Unmatched drones stay in place.
- Output STOP when the accumulated evidence is sufficient to answer. STOP ends exploration immediately for all drones. The answer will be generated separately with the multi-frame QA prompt.
- A frontier is observed free space adjacent to unexplored space. The explored map is updated using a forward-facing camera with horizontal field of view {horizontal_fov_degrees} degrees, vertical field of view {vertical_fov_degrees} degrees, range {sensor_range_m} m, and obstacle occlusion.
- Displacements use fixed world axes: +x North, +y East, +z Down. Yaw is shown in degrees. A blocked move may result in an observed pose different from the selected waypoint.
- Please weigh the stopping timing. The task objective is to collect evidence based on the question and, under the shortest possible maximum UAV path length in the swarm, obtain more accurate and reliable answers in the answering stage.
- Do not stop too early without sufficient exploration. Premature stopping is undesirable.

Output exactly one of:
MOVE
STOP
\end{promptbox}

\begin{promptbox}[label=prm:active_multi_frame_vlm]{Active Multi-Frame VLM Decision-Making}
You are a multimodal embodied QA assistant.
You are given a question and evidence captured by multiple drones during your exploration.
Please choose the next exploration actions for all {num_agents} drones in one decision. Return ONLY one MOVE line per drone, or a single STOP line. Do not provide reasoning, analysis, observations.
Each image in the evidence is provided with its corresponding camera pose information.
All questions are asked from the origin (0 m North/South, 0 m East/West, 0 m Up/Down).

Question:
{question}

Evidence:
{context_text}

Current step: {step}/{max_steps}
Current camera poses [x, y, z, yaw], relative to the same episode origin (x/y/z in metres, yaw in degrees):
{pose_text}

Cumulative flight path length for each drone (metres; sum of 3D x/y/z displacement between consecutive observed poses, excluding yaw changes):
{path_distance_text}

Previous actions:
{action_history}

Optional waypoints [dx,dy,dz] (15 m; blocked directions omitted):
Same coordinate system as MOVE. Other waypoints are also allowed.
{waypoint_text}

Exploration instructions:
- Gather visual evidence needed to answer the question. Use the historical and current images together to track what you have already inspected and what remains unknown.
- Choose viewpoints that resolve the missing information. Inspect relevant objects from useful angles, turn to scan unseen areas, and avoid repeatedly revisiting the same view.
- Choose an individual MOVE for each drone using its own views and pose. Coordinate drones to inspect complementary areas and avoid redundant exploration. Each drone ID must match the IDs in the evidence and current poses.
- Please move to a clear area. If you move into an occupied area, the drone may get stuck. If movement appears blocked (the pose does not change or the change does not match the desired movement), try move to another direction.
- When exploring, output exactly one MOVE for every drone, ordered by drone ID starting at 0.
- dx, dy, dz are displacements in metres along fixed world axes: +x North, +y East, +z Down. Negative values move South, West and up. They are not relative to the camera's heading.
- yaw is the new absolute camera yaw in degrees, not a rotation increment. Use values in [-180, 180]. A MOVE with dx=dy=dz=0 can turn the cameras in place.
- Output STOP when the accumulated evidence is sufficient to answer. Output it alone, without any MOVE lines or drone IDs. STOP ends exploration immediately for all drones. The answer will be generated separately from the collected evidence.
- Please weigh the stopping timing. The task objective is to collect evidence based on the question and, under the shortest possible maximum UAV path length in the swarm, obtain more accurate and reliable answers in the answering stage.

To continue exploring, replace the four placeholders on each line below with numeric values:
{move_format}

Example output for {num_agents} drones:
{move_example}

To end exploration for all drones, output exactly:
STOP
\end{promptbox}

\end{document}